\documentclass[preprint,12pt,3p]{elsarticle}

\usepackage{csquotes}
\usepackage{amsmath}
\usepackage{amssymb} 
\usepackage{xurl}
\usepackage[colorlinks=true, urlcolor=blue]{hyperref}
\usepackage{subcaption}
\usepackage{booktabs}
\MakeOuterQuote{"}
\usepackage{float}
\usepackage{tikz}
\usepackage{dsfont}
\usepackage{multirow}
\usepackage{xcolor}
\usepackage{epstopdf}
\usetikzlibrary{calc, positioning, arrows.meta, fit, backgrounds}

\newcommand\blfootnote[1]{%
  \begingroup
  \renewcommand\thefootnote{}\footnote{#1}%
  \addtocounter{footnote}{-1}%
  \endgroup
}

\journal{Array}
\begin{document}

\begin{frontmatter}

	\title{Explainability-Guided Diversity for Unsupervised Anomaly Detection Ensembles}

	\author[irit,th]{Jordan Levy\corref{cor1}}
	\ead{jordan.levy@irit.fr}

	\author[irit,ird]{Paul Saves}

	\author[irit]{Moncef Garouani}

	\author[irit]{Nicolas Verstaevel}

	\author[irit]{Benoit Gaudou}

	\author[th]{Vincent Talon}

	\cortext[cor1]{Corresponding author}

	\address[irit]{Université Toulouse Capitole, IRIT, Toulouse, France}

	\address[th]{Soben, TwinswHeel, Fontanes, France}

	\address[ird]{IRD, UMI 209 UMMISCO, Sorbonne Université, Paris, France}

	\begin{abstract}
		Diversity in ensembles of Unsupervised Anomaly Detection (UAD) remains challenging due to the absence of ground-truth labels. While combining complementary detectors improves ensemble performance, maximizing diversity blindly fails when weak detectors are present. In this work, we conduct an analytical study of explanation-based ensemble diversity in UAD, shifting diversity evaluation from 1-dimensional anomaly scores to internal feature attributions and marginal effects. Across a benchmark of 80 selected datasets (23 real-world and 57 synthetic variants spanning 4 anomaly types, between 3 and 166 dimensions) and 14 diverse UAD models, we evaluate 8 diversity metrics derived from local (KernelSHAP, LIME) and global (ALE, PD) explainers against conventional output-based baselines. Comparing purely unsupervised raw correlations with performance-controlled partial correlations yields three core findings. First, when individual performance is unknown, accurate detectors converge while failing detectors diverge arbitrarily, creating a \textit{minority-error trap} that causes output baselines to fail on nearly 75\% of datasets, whereas explainability metrics remain far more resilient. Second, once individual performance is controlled via partial correlation, all metrics achieve significant positive complementarity; whereas output baselines remain unstable across datasets, global ALE and local SHAP provide far greater regularity (exceeding $80\%$ positive datasets for ALE with nearly half the standard deviation), with $D_{\mathrm{Pearson}}^{\mathrm{ALE}}$ ranking in the top statistical clique. Third, ALE outperforms PD and SHAP outperforms LIME, while rank-based NDCG metrics better resist high-dimensional dilution ($d > 10$). Together, these findings identify global ALE and rank-based SHAP as reliable complementarity signals for future ensemble selectors pairing XAI diversity with unsupervised performance estimation.
	\end{abstract}


\end{frontmatter}

\vspace{-10pt}
\blfootnote{This article substantially broadens and enriches the preliminary work presented in~\cite{levy2026analyzing}.}

\section{Introduction}

In critical systems, ranging from cybersecurity to robotics, anomaly detection plays a key role in ensuring safety and reliability. Anomalies are typically rare, heterogeneous, and significantly deviate from normal data patterns. Anomaly detection algorithms first learn a representation of normality and then assign an outlier score to each data point based on its deviation from this learned behavior~\cite{aggarwal2016outlier}. Consequently, each algorithm relies on an implicit hypothesis of what constitutes normality. For instance, some methods are based on distance metrics, while others rely on probabilistic modeling~\cite{ruff2021unifying}.

In many real-world settings, obtaining labeled anomalies is expensive or infeasible, as anomalous events are rare, costly to generate, or hazardous to induce (\textit{e.g.}, in the nuclear industry, where detection must operate without waiting for faults to occur)~\cite{oh2022anomalies}. Even when anomaly reproduction is feasible, as in robotics, anticipating every possible anomaly remains impossible due to environmental unpredictability~\cite{chirayil2024anomaly}. To address this, practitioners typically rely on semi-supervised or purely unsupervised approaches. However, semi-supervised methods demand a strictly anomaly-free training dataset to accurately model normal behavior. As a result, purely Unsupervised Anomaly Detection (UAD) operating on unlabeled and potentially polluted data frequently emerges as the most pragmatic paradigm~\cite{aggarwal2016outlier}.

Because ground-truth labels are absent and "normal" behavior cannot be exhaustively predefined, UAD models must rely on their own implicit mathematical assumptions to separate inliers from outliers (\textit{e.g.}, relying on distance-based or probabilistic density constraints). However, no single assumption is universally appropriate across all applications~\cite{aggarwal2016outlier}. As highlighted by the \textit{no free lunch} theorem, no single detector consistently outperforms others across all datasets~\cite{wolpert2002no}, a result that also holds for anomaly detection~\cite{han2022adbench}. Consequently, selecting the optimal algorithm for a specific real-world application is extremely challenging. While general UAD benchmarks exist~\cite{han2022adbench}, practitioners cannot reliably evaluate and compare models on their specific data. As noted earlier, ground-truth labels for the target domain may be completely unavailable, or the dataset itself may be erroneous and polluted~\cite{liu2024elephant}. Nevertheless, the choice of algorithm remains critical, as an inappropriate selection can significantly degrade performance~\cite{aggarwal2016outlier}.

A strategy to address this challenge is to combine multiple detectors within an ensemble framework, thereby leveraging complementary modeling assumptions about anomalies. Ensemble methods have been widely adopted and demonstrate strong empirical performance across diverse anomaly detection scenarios~\cite{aggarwal2016outlier}. Their effectiveness stems from their ability to aggregate models with different inductive biases, enabling them to detect a broader spectrum of anomalies. In this context, diversity among base detectors is a key factor driving improved detection performance~\cite{schubert2012evaluation}. However, selecting appropriate base detectors remains a major challenge, particularly in UAD, where ground-truth labels are unavailable. While effective, ensemble-based methods require both accuracy and diversity among the models leveraged~\cite{schubert2012evaluation}; identifying such complementarities and properties among the detectors remains an open problem~\cite{ma2023need}.

In our previous work~\cite{levy2026analyzing}, we demonstrated that feature attributions from Shapley Additive Explanations (SHAP)~\cite{lundberg2017unified} can effectively assess ensemble diversity by capturing the internal decision-making mechanisms of base models. Specifically, we used KernelSHAP, a model-agnostic estimation method of SHAP, to generate these attributions. Ensembles constructed using diversity metrics derived from KernelSHAP generally outperformed those based on traditional output-based measures, such as raw anomaly scores. This performance gain is a practical demonstration of the \textit{Rash\=omon Effect}~\cite{breiman2001statistical}: a phenomenon where multiple models yield identical prediction scores but rely on entirely divergent internal logic and feature representations. By leveraging Explainable Artificial Intelligence (XAI) to capture these underlying strategic differences, we achieve a more precise and robust assessment of model complementarity than score-based metrics allow.

Crucially, the primary novelty of our framework lies in shifting the diversity evaluation paradigm from the 1-dimensional output space to the high-dimensional explanation space. Rather than relying on simple prediction disagreement, which fails to capture how models process information, our approach leverages XAI attributions to measure explanation-based diversity. This explanation-space perspective clarifies whether detectors learn different representations of normality or disagree on errors, offering a diagnostic lens for studying ensemble complementarity.

However, KernelSHAP presents significant practical and theoretical limitations, notably its prohibitive computational cost and its inherent assumption of feature independence~\cite{molnar2020interpretable,huang2024failings}. To address these drawbacks, this paper expands upon our previous methodology by evaluating a broader spectrum of both local and global explainability techniques: Local Interpretable Model-agnostic Explanations (LIME)~\cite{ribeiro2016should}, Partial Dependence (PD)~\cite{friedman2001greedy}, and Accumulated Local Effects (ALE)~\cite{apley2020visualizing}. This extension leads to three major contributions:

\begin{itemize}
	\item A generalized framework for quantifying ensemble diversity without ground-truth labels. This framework extends previous SHAP-based approaches by integrating an alternative local method (LIME) alongside global explainability techniques (ALE and PD).
	\item A comprehensive comparative analysis of local and global explainability techniques (SHAP, LIME, PD, and ALE) for diagnosing diversity and measuring model complementarity in UAD across 80 benchmark datasets (23 real-world datasets and 57 synthetic variants generated across four anomaly types) spanning low- and high-dimensional regimes ($3 \le d \le 166$).
	\item An empirical and statistical investigation comparing purely unsupervised diversity with performance-controlled complementarity via partial correlation. We demonstrate the \textit{minority-error trap} that causes output-based diversity baselines to fail in unsupervised settings, compare the stability of XAI methods once individual performance is controlled, and analyze how feature dimensionality ($d \le 10$ vs.\ $d > 10$) affects uniform versus rank-based explanation metrics.
\end{itemize}

The remainder of this article is organized as follows. Section~\ref{sec:rltdwork} reviews the related literature. Section~\ref{sec:methodo} details our proposed methodology, followed by an outline of the experimental setup in Section~\ref{sec:exp}. In Section~\ref{sec:impactofxai}, we analyze the impact of explainability on ensemble diversity in a purely unsupervised setting and demonstrate the minority-error trap. Section~\ref{sec:divperftradeoff} extends these findings by controlling for individual model performance via partial correlation, analyzing the impact of feature dimensionality, and evaluating computational cost. Finally, Section~\ref{sec:conclusion} summarizes our contributions and suggests promising directions for future research.

\section{Research Background and Related Work}
\label{sec:rltdwork}

This section provides the foundational background for our methodology, sequentially covering UAD, diversity in ensemble learning, and an overview of explainability methods.

\subsection{Unsupervised Anomaly Detection Algorithms}

Unsupervised anomaly detection is a widely studied problem~\cite{ruff2021unifying} with a broad range of algorithms proposed in the literature. Each method relies on implicit assumptions regarding the nature of anomalies, leading to different modeling paradigms.
Distance-based approaches, such as $k$-Nearest Neighbors (KNN)~\cite{ramaswamy2000efficient}, Local Outlier Factor (LOF)~\cite{breunig2000lof}, and Cluster-Based Local Outlier Factor (CBLOF)~\cite{he2003discovering}, characterize anomalies based on their deviation from neighboring data points. Reconstruction-based methods, including autoencoders~\cite{sakurada2014anomaly} and Principal Component Analysis (PCA)~\cite{shyu2003novel}, learn representations of normal data and identify anomalies through high reconstruction errors.
Probabilistic approaches, such as Histogram-Based Outlier Score (HBOS)~\cite{goldstein2012histogram}, Empirical Cumulative Distribution-based Outlier Detection (ECOD)~\cite{li2022ecod}, Gaussian Mixture Models (GMM)~\cite{aggarwal2016outlier}, Minimum Covariance Determinant (MCD)~\cite{hardin2004outlier}, and Copula-Based Outlier Detection (COPOD)~\cite{li2020copod}, assume an underlying data distribution and detect deviations from it. In contrast, one-class classification methods, including One-Class Support Vector Machines (OCSVM)~\cite{scholkopf1999support} and Deep Support Vector Data Description (DeepSVDD)~\cite{ruff2018deep}, aim to learn a boundary that encloses normal instances. Finally, isolation-based and projection-based methods, such as Isolation Forest (IForest)~\cite{liu2008isolation} and Lightweight Online Detector of Anomalies (LODA)~\cite{pevny2016loda}, rely on random partitioning or subspace projections to isolate anomalous observations.

Although categorizing anomaly detection algorithms into broad families provides a useful taxonomy, this classification is often too rigid. In practice, modern algorithms frequently overlap, and their true distinctions lie in the specific assumptions they make to learn from data. Because these underlying assumptions vary, each model performs differently depending on the specific characteristics of the data. As a result, empirical studies show that no single detector achieves optimal performance across all datasets~\cite{han2022adbench}. Consequently, combining multiple models into an ensemble has emerged as a robust strategy to mitigate individual model weaknesses and enhance overall detection performance~\cite{aggarwal2016outlier, schubert2012evaluation, rayana2016less}.

\subsection{Ensemble Learning and Diversity}

Ensemble learning aims at improving predictive performance by combining multiple learners that solve the same task. Unlike traditional approaches that train a single model on a dataset, ensemble learning trains a collection of base models and aggregates their outputs~\cite{zhou2025ensemble}. Such approaches have been successfully applied across tasks of classification, clustering, and UAD, often yielding improved robustness and performance~\cite{rayana2016sequential}. Different paradigms have been proposed in the literature~\cite{aggarwal2015data}, namely:

\begin{itemize}

	\item \textbf{Bagging}: This method trains multiple models on different subsets of the training data, usually generated by sampling with replacement, and aggregates their predictions via averaging or voting. In anomaly detection, this often consists of combining outlier scores produced by different detectors. Random Forest is an example of a bagging-based machine learning model~\cite{ho1995random}.

	\item \textbf{Boosting}: This paradigm sequentially trains models by emphasizing instances that are difficult to model, as exemplified by Extreme Gradient Boosting (XGBoost)~\cite{chen2015xgboost}.

	\item \textbf{Stacking}: This approach combines multiple base learners by training a meta-model on their outputs. Recent methods, such as XStacking~\cite{garouani2025xstacking}, demonstrate the effectiveness of this paradigm for building accurate and interpretable ensembles.

	\item \textbf{Model Combination}: This paradigm aggregates the outputs of multiple different models to ensure that the bias of any single algorithm does not dominate the results. In the context of UAD, where ground-truth labels are unavailable to train a meta-classifier, this translates to selecting $k$ distinct base models and combining their anomaly scores using an unsupervised aggregation function to establish a robust final consensus. SELECT~\cite{rayana2016less} is an example of a model combination strategy for UAD algorithms.
\end{itemize}

All of these paradigms aim to combine multiple models in order to have a high-performing ensemble. An important key factor for each of these paradigms is diversity, defined as a measure of disagreement among the different models within an ensemble, independent of the true labels~\cite{wood2023unified}. In this context, base models can differ in their underlying algorithmic architectures, their hyperparameter configurations, or the specific subsets of data on which they are trained. Selecting diverse models is crucial as combining the outputs of several detectors yields a tangible benefit only when they disagree on certain inputs~\cite{krogh1994neural}. Because of this, diversity is often considered the "holy grail" of ensemble learning~\cite{zhou2025ensemble}, though maintaining adequate individual model performance remains a requirement~\cite{wood2023unified}. The necessity of both factors is formally captured by the bias-variance-diversity decomposition, which defines the expected loss of an ensemble as~\cite{wood2023unified}:
\begin{equation}
	\label{eq:loss}
	\mathbb{E}[\mathcal{L}_{\mathrm{ens}}] = \frac{1}{M}\sum_{m=1}^{M} \mathcal{B}_m + \frac{1}{M}\sum_{m=1}^{M} \mathcal{V}_m - {D_M},
\end{equation}
where $\mathbb{E}[\mathcal{L}_{\mathrm{ens}}]$ is the expected generalization error of the ensemble, $M$ is the number of base models, $\mathcal{B}_m$ and $\mathcal{V}_m$ are the bias and variance of the $m$-th base model, and $D_M$ is the ensemble diversity.
In this formulation, bias and variance refer to the standard components of generalization error for a single model~\cite{geman1992neural}, which collectively dictate the individual model performance~\cite{wood2023unified}. Therefore, minimizing the expected loss of an ensemble mathematically requires minimizing individual model errors while simultaneously maximizing their diversity. Beyond pure predictive gains, such diverse and competent ensembles also offer greater computational efficiency than single massive models, robustness to adversarial attacks, and the ability to mitigate covariate shift~\cite{wood2023unified}.

To construct a diverse ensemble, two complementary strategies are commonly distinguished: diversity assessment and diversity induction~\cite{zimek2014ensembles}. Diversity assessment aims to quantify the level of disagreement among a set of pre-trained base learners in order to evaluate or select the most complementary models. In contrast, diversity induction seeks to enforce differences during training by modifying algorithms, hyperparameters, or input data. Classic examples of induced diversity include bagging and boosting, where models are trained on different data subsets to promote diversity. However, not all paradigms can be easily applied in the context of UAD, such as boosting, as it relies on labeled data to iteratively focus on previously misclassified instances. In contrast, some other paradigms, like model combination, do not require labels, making them more suitable for unsupervised settings.

While diversity is readily evaluated in supervised learning, its assessment in UAD is significantly more challenging due to the absence of ground-truth labels. Consequently, existing literature often characterizes UAD diversity through direct model outputs. For instance, Schubert \textit{et al.}~\cite{schubert2012evaluation} used weighted Pearson correlations between anomaly scores to show that diverse algorithmic hypotheses yield superior performance. Similarly, Campos et al.~\cite{campos2021unsupervised} measured the dissimilarity of reconstruction errors to optimize diversity in autoencoder ensembles. Other approaches, such as SELECT~\cite{rayana2016less}, bypass explicit diversity optimization entirely, relying instead on a pseudo-ground truth derived from model consensus to evaluate base learners. However, these traditional methods rely solely on output representations and often fail to capture differences in the underlying decision-making behavior of the models.

This work addresses this limitation by focusing on a model combination ensemble composed of heterogeneous algorithms. Assessing diversity through traditional model outputs may be suboptimal in UAD, as it may prevent the internal behavior of the models from being accurately captured. Instead, we assess diversity by mixing fundamentally different modeling assumptions and propose a novel method to assess this diversity using explainability metrics. By analyzing feature attributions rather than just output scores, our approach accurately characterizes and quantifies the underlying decision-making divergence of different UAD models, even in the complete absence of ground-truth labels.

\subsection{Explainability}

Explainability in machine learning aims to make the decision-making processes of complex models more comprehensible. Explainability methods can be broadly categorized into model-specific and model-agnostic approaches~\cite{molnar2020interpretable}. Model-specific methods are tailored to particular architectures; for instance, integrated gradients~\cite{sundararajan2017axiomatic} are designed exclusively for neural networks. Conversely, model-agnostic methods treat the model as a black box, relying solely on input-output pairs to generate explanations. A significant advantage of agnostic methods is their versatility across any model type. They are typically applied \textit{post hoc}, meaning the explanations are generated after the model has been fully trained.

Model-agnostic techniques are divided by their scope into local and global methods~\cite{molnar2020interpretable}. Local explainability focuses on understanding the individual predictions, with famous examples being Shapley Additive Explanations (SHAP)~\cite{lundberg2017unified} and Local Interpretable Model-agnostic Explanations (LIME)~\cite{ribeiro2016should}. Specifically, SHAP relies on cooperative game theory to calculate Shapley values, quantifying the marginal contribution of each feature to the final prediction. LIME generates local fidelity by training a simple and interpretable surrogate model (such as a linear regression) to approximate the black box model's behavior in the immediate surroundings of the target instance.

Global explainability, on the other hand, captures the behavior of the model across an entire dataset. Examples are Partial Dependence (PD)~\cite{friedman2001greedy} and Accumulated Local Effects (ALE)~\cite{apley2020visualizing}. PD evaluates the average marginal effect of one or two features on the predicted outcome by aggregating ICE~\cite{goldstein2015peeking} curves across the entire dataset. However, PD fundamentally assumes feature independence, which can produce misleading results by evaluating unrealistic data points when inputs are highly correlated. ALE mitigates this issue by calculating the average differences in predictions across small, localized intervals of the feature space. By utilizing conditional distributions rather than marginal ones, ALE provides robust global explanations even in the presence of strong feature correlations.

While these approaches share the same fundamental objective of explainability, recent studies have demonstrated that different methods can yield diverging, and sometimes conflicting, explanations for the same underlying predictions~\cite{krishna2022disagreement}. Motivated by this methodological variance, we propose to employ the four model-agnostic techniques (SHAP and LIME for local feature attributions, and PD and ALE for global feature effects) to quantify ensemble diversity. By leveraging this diverse suite of explainers, we aim not only to capture the underlying decision-making divergence of the base anomaly detectors but also to evaluate which level of explainability (local versus global) and which specific mathematical formulation (\textit{e.g.}, game-theoretic marginal contributions versus conditional localized effects) provides the most reliable measure of model complementarity.

\section{Computing Diversity from Explainability Metrics}
\label{sec:methodo}

Building upon our previous work, we compute the diversity of explainability metrics using pairwise similarity matrices~\cite{levy2026analyzing}. This section introduces the theoretical foundation and the computation of these matrices. Specifically, our contribution lies in formalizing a unified framework that maps local and global XAI agreements (Pearson, NDCG, and MAE) into standardized pairwise diversity matrices for unsupervised anomaly detection.

\subsection{Problem Setting}
We consider a purely unsupervised anomaly detection (UAD) problem, where the goal is to identify anomalous samples within an unlabeled dataset $\mathcal{D} = \{x_1, \dots, x_n\}$ containing $n$ instances in a $d$-dimensional feature space. Crucially, we assume that ground-truth labels are completely unavailable. Let $\mathcal{M} = \{ M_1, M_2, \dots, M_m \}$ be a set of $m$ anomaly detection base models. For a given dataset, every model $M_i$ produces an anomaly score output vector $s_i = M_i(\mathcal{D}) \in \mathbb{R}^n$, where $s_i^{(k)}$ is the anomaly score of the $k^\text{th}$ input point according to the $i^\text{th}$ model.

Our objective is to measure and analyze the diversity of these models based on their internal explanatory behavior. Because ground-truth labels are inaccessible, traditional performance-based model selection is impossible. However, maximizing diversity alone is not enough to build a good ensemble, as weak models can distort diversity scores. Instead of proposing a standalone selection algorithm, we examine why naive diversity fails when poor models are present and identify which XAI metrics remain reliable once individual model performance is controlled. These findings provide a clear basis for future ensemble methods that combine XAI diversity with an unsupervised estimate of model performance.

\subsection{Theoretical Motivation}
\label{sec:theoriticalmotivation}

Traditional ensemble diversity in UAD relies on the output representations of the base models, comparing anomaly score vectors $s_i \in \mathbb{R}^n$~\cite{gong2019diversity}.
However, we argue that this output-based comparison is theoretically insufficient because it suffers from dimensionality compression~\cite{yu2022can}.
Mathematically, computing an anomaly score acts as a many-to-one projection from a $d$-dimensional feature space to a 1-dimensional scalar ($ \mathbb{R}^d \rightarrow \mathbb{R} $). This drastic compression inherently obfuscates the topological structure of the underlying decision boundaries.
Consequently, traditional diversity metrics fall victim to the \textit{Rash\=omon Effect}: multiple models may assign highly similar anomaly scores to a given instance despite relying on entirely different internal logic~\cite{pham2026enhancing}. In such cases, output-based metrics will incorrectly quantify the models as similar, even though their inductive biases are complementary.

By shifting the diversity evaluation from the output space to the explanation space, our framework bypasses this information loss.
Explainability methods like SHAP or LIME generate a feature attribution matrix $A \in \mathbb{R}^{n \times d}$. By projecting the explanation back into the original input dimensions ($ \mathbb{R}^d $), this matrix effectively recovers the high-dimensional structure and preserves the multidimensional nature of the model's reasoning~\cite{pham2026enhancing}.
Therefore, we demonstrate that explanation-based similarity provides a higher-fidelity surrogate for capturing the divergence in underlying hypotheses rather than relying merely on a compressed output consensus. Crucially, we extend the use of these explanation matrices beyond SHAP to both local and global explainability methods in the challenging domain of UAD.

From an ensemble error reduction perspective, the bias-variance-diversity decomposition in Equation~\ref{eq:loss} establishes that ensemble generalization error decreases as base model diversity ($D_M$) increases. Explanation-based diversity connects directly to this principle: detectors that rely on distinct features necessarily form different decision boundaries across the input space. Consequently, when base models perform well, their prediction errors are less likely to coincide, which feeds into the diversity term $D_M$ that reduces overall ensemble error. While our work provides an empirical validation of this mechanism in unsupervised settings, establishing an analytical closed-form bound linking feature attributions to generalization error remains an open theoretical direction.

\subsection{Overview}
Four distinct explainability methods are used: two local approaches (SHAP and LIME) and two global approaches (PD and ALE). We deliberately select model-agnostic techniques to ensure our analytical framework remains universally applicable across all tabular unsupervised anomaly detectors.

We first compute the pairwise similarity matrix $S$ from the output of the explainability methods. It quantifies how similarly two models in $\mathcal{M}$ explain their predictions. Every resulting similarity matrix is strictly bounded within the $[0, 1]$ interval to ensure standardized interpretation and fair comparability across all methods.

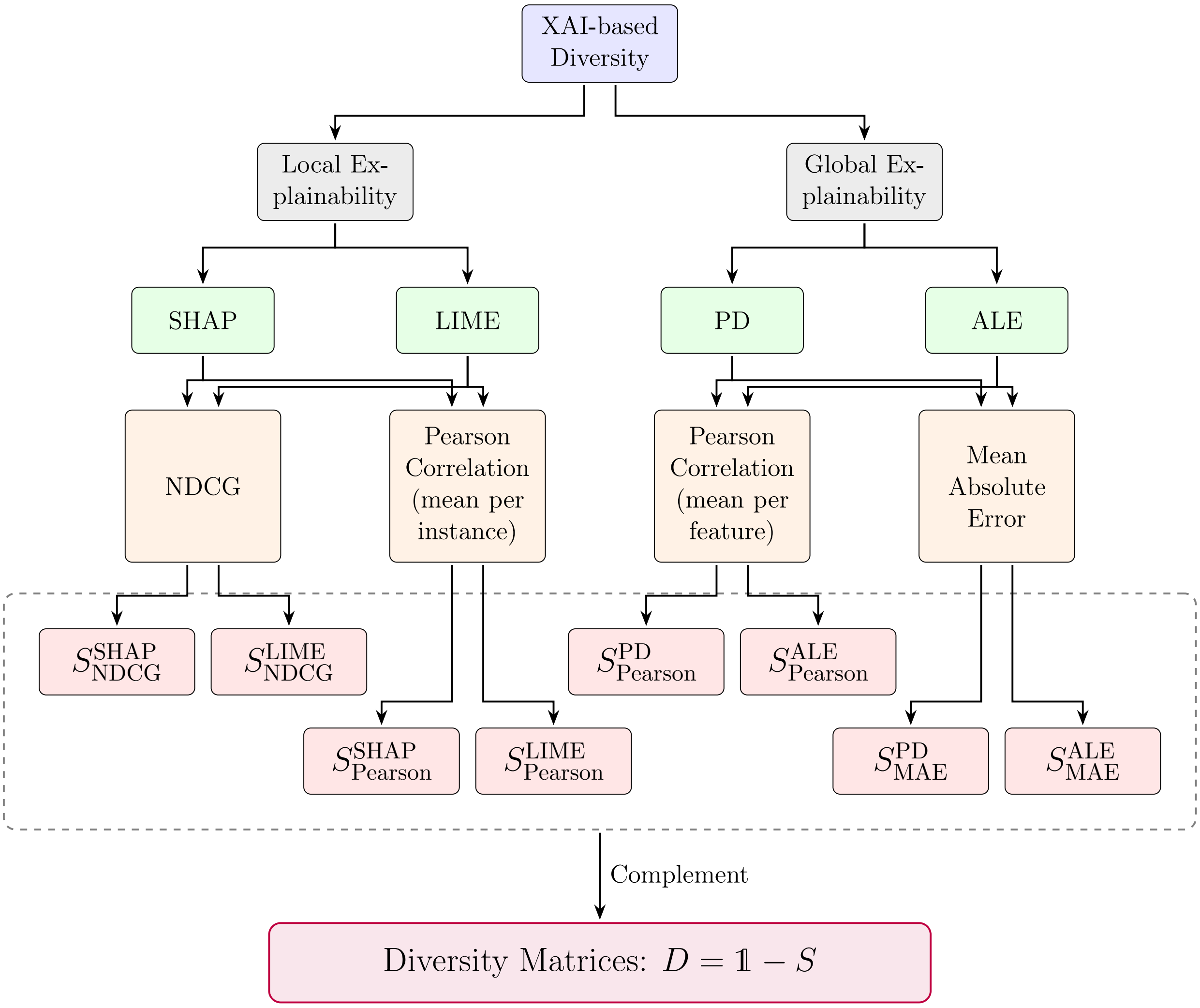
\begin{figure}[htb!]
	\centering
	\resizebox{\textwidth}{!}{%
		\begin{tikzpicture}[
				base/.style = {rectangle, draw=black, minimum width=2.2cm, minimum height=1cm, text centered, rounded corners=3pt, font=\small, inner sep=5pt},
				root/.style = {base, fill=blue!10, text width=2cm},
				category/.style = {base, fill=gray!15, text width=2cm},
				method/.style = {base, fill=green!10, text width=1.8cm, minimum width=2cm},
				metric/.style = {base, fill=orange!10, text width=2cm, minimum height=2.3cm},
				matrix/.style = {base, fill=red!10, text width=2cm, minimum height=1cm, font=\large},
				dist_block/.style = {rectangle, draw=purple, thick, fill=purple!10, minimum width=10cm, minimum height=1.2cm, text centered, rounded corners=5pt, font=\large},
				arrow/.style = {->, >=Stealth, thick, shorten >=1pt, shorten <=1pt},
				catbox/.style = {draw=gray, dashed, thick, rounded corners=5pt, inner sep=10pt}
			]

			\node (xai) [root] {XAI-based Diversity};

			\node (local) [category] at ($(xai.south) + (-4.0cm, -1.5cm)$) {Local Explainability};
			\node (global) [category] at ($(xai.south) + (4.0cm, -1.5cm)$) {Global Explainability};

			\node (shap) [method] at ($(local.south) + (-2.0cm, -1.5cm)$) {SHAP};
			\node (lime) [method] at ($(local.south) + (2.0cm, -1.5cm)$) {LIME};
			\node (pd) [method] at ($(global.south) + (-2.0cm, -1.5cm)$) {PD};
			\node (ale) [method] at ($(global.south) + (2.0cm, -1.5cm)$) {ALE};

			\node (ndcg) [metric] at ($(shap.south) + (0, -2.0cm)$) {NDCG};
			\node (pearson_inst) [metric] at ($(lime.south) + (0, -2.0cm)$) {Pearson\\Correlation\\(mean per instance)};

			\node (pearson_feat) [metric] at ($(pd.south) + (0, -2.0cm)$) {Pearson\\Correlation\\(mean per feature)};
			\node (mae) [metric] at ($(ale.south) + (0, -2.0cm)$) {Mean Absolute Error};

			\node (mat_shap_ndcg) [matrix] at ($(ndcg.south) + (-1.3cm, -1.5cm)$) {$S_{\mathrm{NDCG}}^{\mathrm{SHAP}}$};
			\node (mat_lime_ndcg) [matrix] at ($(ndcg.south) + (1.3cm, -1.5cm)$) {$S_{\mathrm{NDCG}}^{\mathrm{LIME}}$};
			\node (mat_shap_pearson) [matrix] at ($(pearson_inst.south) + (-1.3cm, -3cm)$) {$S_{\mathrm{Pearson}}^{\mathrm{SHAP}}$};
			\node (mat_lime_pearson) [matrix] at ($(pearson_inst.south) + (1.3cm, -3cm)$) {$S_{\mathrm{Pearson}}^{\mathrm{LIME}}$};

			\node (mat_pdp_pearson) [matrix] at ($(pearson_feat.south) + (-1.3cm, -1.5cm)$){$S_{\mathrm{Pearson}}^{\mathrm{PD}}$};
			\node (mat_ale_pearson) [matrix] at ($(pearson_feat.south) + (1.3cm, -1.5cm)$) {$S_{\mathrm{Pearson}}^{\mathrm{ALE}}$};
			\node (mat_pdp_mae) [matrix] at ($(mae.south) + (-1.3cm, -3cm)$) {$S_{\mathrm{MAE}}^{\mathrm{PD}}$};
			\node (mat_ale_mae) [matrix] at ($(mae.south) + (1.3cm, -3cm)$) {$S_{\mathrm{MAE}}^{\mathrm{ALE}}$};

			\begin{scope}[on background layer]
				\node (matrix_scope) [catbox, fit=(mat_shap_ndcg) (mat_lime_pearson) (mat_pdp_pearson) (mat_ale_mae), inner sep=15pt, fill=white] {};
			\end{scope}

			\node (dist_space) [dist_block] at ($(matrix_scope.south) + (0, -2.0cm)$) {Diversity Matrices: $D = \mathds{1} - S$};

			\draw [arrow] (matrix_scope.south) -- (dist_space.north) node[midway, right, font=\small, text=black] {Complement};


			\draw [arrow] ($(xai.south)!0.2!(xai.south west)$) -- ++(0,-0.5cm) -| (local.north);
			\draw [arrow] ($(xai.south)!0.2!(xai.south east)$) -- ++(0,-0.5cm) -| (global.north);

			\draw [arrow] (local.south) -- ++(0,-0.4cm) -| (shap.north);
			\draw [arrow] (local.south) -- ++(0,-0.4cm) -| (lime.north);
			\draw [arrow] (global.south) -- ++(0,-0.4cm) -| (pd.north);
			\draw [arrow] (global.south) -- ++(0,-0.4cm) -| (ale.north);

			\draw [arrow] (shap.south) -- ++(0,-0.4cm) -| ($(ndcg.north)!0.2!(ndcg.north west)$);
			\draw [arrow] (shap.south) -- ++(0,-0.4cm) -| ($(pearson_inst.north)!0.2!(pearson_inst.north west)$);

			\draw [arrow] (lime.south) -- ++(0,-0.5cm) -| ($(ndcg.north)!0.2!(ndcg.north east)$);
			\draw [arrow] (lime.south) -- ++(0,-0.5cm) -| ($(pearson_inst.north)!0.2!(pearson_inst.north east)$);

			\draw [arrow] (pd.south) -- ++(0,-0.4cm) -| ($(pearson_feat.north)!0.2!(pearson_feat.north west)$);
			\draw [arrow] (pd.south) -- ++(0,-0.4cm) -| ($(mae.north)!0.2!(mae.north west)$);

			\draw [arrow] (ale.south) -- ++(0,-0.5cm) -| ($(pearson_feat.north)!0.2!(pearson_feat.north east)$);
			\draw [arrow] (ale.south) -- ++(0,-0.5cm) -| ($(mae.north)!0.2!(mae.north east)$);

			\draw [arrow] ($(ndcg.south)!0.2!(ndcg.south west)$) -- ++(0,-0.5cm) -| (mat_shap_ndcg.north);
			\draw [arrow] ($(ndcg.south)!0.2!(ndcg.south east)$) -- ++(0,-0.5cm) -| (mat_lime_ndcg.north);

			\draw [arrow] ($(pearson_inst.south)!0.2!(pearson_inst.south west)$) -- ++(0,-2.1cm) -| (mat_shap_pearson.north);
			\draw [arrow] ($(pearson_inst.south)!0.2!(pearson_inst.south east)$) -- ++(0,-2.1cm) -| (mat_lime_pearson.north);

			\draw [arrow] ($(pearson_feat.south)!0.2!(pearson_feat.south west)$) -- ++(0,-0.5cm) -| (mat_pdp_pearson.north);
			\draw [arrow] ($(pearson_feat.south)!0.2!(pearson_feat.south east)$) -- ++(0,-0.5cm) -| (mat_ale_pearson.north);

			\draw [arrow] ($(mae.south)!0.2!(mae.south west)$) -- ++(0,-2.1cm) -| (mat_pdp_mae.north);
			\draw [arrow] ($(mae.south)!0.2!(mae.south east)$) -- ++(0,-2.1cm) -| (mat_ale_mae.north);

		\end{tikzpicture}
	}
	\caption{Flowchart summarizing the proposed XAI-based diversity methodology, mapping four XAI methods across multiple evaluation metrics to generate eight pairwise similarity matrices $S$, which are then converted into diversity matrices $D$.}
	\label{fig:methodology_flowchart}
\end{figure}

The robustness of an ensemble relies on the complementary nature of its base learners. Therefore, our primary interest lies in how these models differ. Consequently, we transform these similarities into their complement, yielding dissimilarity matrices $D$. In the context of ensemble learning, we use these dissimilarity matrices as a diversity measure between all of the models. For this reason, we will simply refer to $D$ as diversity matrices for the remainder of this paper. Figure~\ref{fig:methodology_flowchart} summarizes our methodology for computing these eight diversity matrices $D$ from their corresponding similarity matrices $S$.

\subsection{Similarity Matrices from Local Explainability Metrics}

We construct pairwise similarity matrices $S_{e}^{x} \in \mathbb{R}^{m \times m}$ to systematically compare the interpretative behaviors of the models, where the superscript $x \in \{\mathrm{SHAP}, \mathrm{LIME}\}$ denotes the local XAI method used, and the subscript $e \in \{\mathrm{Pearson}, \mathrm{NDCG}\}$ denotes the evaluation metric. Local explainability methods such as SHAP and LIME yield a feature attribution matrix $A \in \mathbb{R}^{n \times d}$ for a given model, providing an individual importance score for each of the $d$ features across $n$ instances. We evaluate these instance-level attributions using two complementary metrics to construct pairwise similarity matrices between models and quantify their local interpretative agreement.

\subsubsection{Instance-Level Dynamics via Mean Pearson Correlation}
For each instance $k$, we compute the Pearson correlation coefficient $r_k$ between the feature attribution vectors of Model A ($A^A_k$) and Model B ($A^B_k$). This metric captures the linear relationship and preserves the sign of the feature impacts. Furthermore, following our normalized framework, we linearly scale the original correlation from $[-1, 1]$ to $[0, 1]$. Thus, the overall similarity score is defined as the average of the scaled correlations across all $n$ instances:

\begin{equation}
	[S_{\mathrm{Pearson}}^{x}]_{A,B} = \frac{1}{n} \sum_{k=1}^{n} \frac{1+r_k}{2}.
\end{equation}

\subsubsection{Ranked Importance via Mean NDCG}
To capture ranking consistency between feature importances rather than linear dynamics, we compute a similarity metric based on Normalized Discounted Cumulative Gain (NDCG)~\cite{burges2005learning}. Because local attribution scores natively include negative values, we first take the absolute values of the attribution vectors $|A_k^A|$ and $|A_k^B|$ for instance $k$ so that the $d$ features are ranked strictly by magnitude. While taking absolute values disregards the attribution sign, sign agreement is already captured by our Pearson-based metric $S_{\mathrm{Pearson}}$, whereas NDCG specifically evaluates the hierarchy of feature importance.

The standard NDCG evaluates how well the feature ranking produced by one model captures the true relevance scores of another. If we treat Model A as the reference (providing the true relevance) and Model B as the evaluated model (providing the ranking), the Discounted Cumulative Gain (DCG) for instance $k$ is defined as:

\begin{equation}
	\mathrm{DCG}_k(|A^A_k|, |A^B_k|) = \sum_{j=1}^d \frac{|A^A_{k, \pi^B(j)}|}{\log_2(j+1)},
\end{equation}

where $\pi^B(j)$ is the index of the feature placed at rank $j$ by the evaluated model (Model B), and $|A^A_{k, \pi^B(j)}|$ denotes the absolute attribution score of that specific feature according to Model A. The NDCG is computed as the ratio of the DCG to the Ideal DCG (IDCG), representing the maximum possible DCG score, obtained when features are perfectly sorted by their true relevance (Model A's own ranking). Thus, $\mathrm{NDCG} = \frac{\mathrm{DCG}}{\mathrm{IDCG}}$, which produces a score in the $[0,1]$ interval.

In our framework, the reference model, which is used for IDCG, is interchangeable between the two models. Because this evaluation is inherently asymmetric, we define a symmetric instance-level similarity by averaging the evaluation in both directions as

\begin{equation}
	[S_{\mathrm{NDCG}}^{x}]_{A,B} = \frac{1}{n} \sum_{k=1}^{n} \left( \frac{\mathrm{NDCG}_k(|A^A_k|, |A^B_k|) + \mathrm{NDCG}_k(|A^B_k|, |A^A_k|)}{2} \right).
\end{equation}

If both models yield a similar ranking based on the absolute importance of their top features, their similarity score approaches 1, indicating highly consistent interpretative behavior. Conversely, a score near 0 denotes different feature rankings.

\subsection{Similarity Matrices from Global Explainability Metrics}

Unlike local explainability methods, global techniques like ALE and PD represent feature importance as continuous functional curves. These curves are computed by evaluating the model's response over a specified grid of feature values. Crucially, to avoid unrealistic data combinations, this grid is typically derived from the feature's actual marginal distribution. We construct pairwise similarity matrices $S_{e}^{y} \in \mathbb{R}^{m \times m}$ using both Pearson correlations and Mean Absolute Error (MAE) metrics to quantify the global agreement between two distinct models within our ensemble $\mathcal{M}$. The superscript $y \in \{\mathrm{PD}, \mathrm{ALE}\}$ denotes the global XAI method, and the subscript $e \in \{\mathrm{Pearson}, \mathrm{MAE}\}$ denotes the evaluation metric. By abstracting this comparison, we evaluate model similarity across two complementary geometries: linear correlation of the curve dynamics (Pearson) and standardized point-wise $L_1$ profile discrepancy (MAE).

\subsubsection{Curve Dynamics via Mean Pearson Correlation}

First, we assess whether two models, A and B, agree on the fundamental trajectory and directionality of a feature's marginal effect. For a given feature $j$ evaluated over the grid points, we compute the Pearson correlation $r_j$ between the curves of Model A and Model B. After linearly scaling this correlation to the $[0, 1]$ interval, the overall dynamic similarity score is computed as the average of these scaled correlations across all $d$ features:

\begin{equation}
	[S_{\mathrm{Pearson}}^{y}]_{A,B} = \frac{1}{d} \sum_{j=1}^{d} \frac{1+r_j}{2}.
\end{equation}

By focusing on the linear correlation, we isolate the shape of the interaction, identifying if the models learned the same underlying pattern regardless of their respective prediction scales.

\subsubsection{Standardized Profile Discrepancy via MAE Similarity}

Second, we evaluate the point-wise $L_1$ distance between the curves by calculating the Mean Absolute Error (MAE). On each training split, PD and ALE evaluate both detectors on the same feature-specific grid $\{x_{j,p}\}_{p=1}^{g_j}$ of $g_j$ points for feature $j$. Let $f_M(x_{j,p})$ denote the marginal effect of model $M \in \{A, B\}$ at grid point $p$, with grid mean $\bar{f}_{M,j} = \frac{1}{g_j}\sum_{p=1}^{g_j} f_M(x_{j,p})$ and population standard deviation $\sigma_{M,j} = \sqrt{\frac{1}{g_j}\sum_{p=1}^{g_j}\big(f_M(x_{j,p}) - \bar{f}_{M,j}\big)^2}$. Crucially, to ensure a fair, scale-invariant comparison across algorithms with different anomaly score magnitudes, each feature curve is standardized per feature prior to comparison, with constant (zero-variance) curves mapped to zero:

\[
	\tilde{f}_{M,j}(x_{j,p}) =
	\begin{cases}
		\dfrac{f_M(x_{j,p}) - \bar{f}_{M,j}}{\sigma_{M,j}}, & \text{if } \sigma_{M,j} \ge \epsilon, \\[8pt]
		0,                                                  & \text{if } \sigma_{M,j} < \epsilon,
	\end{cases}
\]
where $\epsilon = 10^{-12}$ prevents division by zero. Because per-feature $z$-score standardization removes raw offsets and amplitudes, the resulting MAE compares standardized curve profiles under the $L_1$ norm (penalizing localized deviations linearly rather than quadratically as in Pearson):

\begin{equation}
	\label{eq:MAE}
	\mathrm{MAE}_{A,B,j}=\frac{1}{g_j}\sum_{p=1}^{g_j}\left|\tilde{f}_{A,j}(x_{j,p})-\tilde{f}_{B,j}(x_{j,p})\right|.
\end{equation}

If both models produce constant curves on feature $j$ ($\sigma_{A,j}, \sigma_{B,j} < \epsilon$), then $\mathrm{MAE}_{A,B,j} = 0$; if only one model is constant, its zero profile is compared against the standardized curve of the active model. Because MAE is an unbounded distance metric, we convert the average feature error ,averaged across the five experimental splits, into a bounded similarity score using a classic absolute exponential kernel~\cite{schoenberg1938metric}:

\begin{equation}
	[S_{\mathrm{MAE}}^{y}]_{A,B} = \exp \left( - \frac{1}{d} \sum_{j=1}^{d} \mathrm{MAE}_{A,B,j} \right),
\end{equation}
with diagonal entries $[S_{\mathrm{MAE}}^{y}]_{A,A} = 1$.

This kernel is symmetric, positive definite, and naturally bounded in $[0, 1]$. Furthermore, it heavily penalizes small deviations near zero, effectively differentiating between highly similar models, while becoming increasingly insensitive to large errors. Thus, models with identical marginal effects yield a similarity score of $1$, whereas significant divergence forces the score toward $0$.

\subsection{Transformation into Diversity Matrices}
To use these relationships as diversity measures within an ensemble framework, we map each similarity matrix $S$ to its diversity matrix $D\in \mathbb{R}^{m \times m}$. Since the similarity metrics are normalized to a maximum value of 1, the pairwise diversity between Model A and Model B is defined as the complement of their similarity:

\begin{equation}
	D = \mathds{1} - S,
\end{equation}

where $\mathds{1}$ is the $m \times m$ matrix of ones. Consequently, a distance matrix $D_{\mathrm{Pearson}}^{\mathrm{SHAP}}$, for instance, directly quantifies the diversity in local reasoning between any two models in the ensemble.

\section{Experimental Setup}
\label{sec:exp}

Our experiments are designed to empirically validate the proposed framework by addressing three primary research questions:
\begin{itemize}
	\item \textbf{RQ1}: To what extent can explainability metrics reliably capture and quantify diversity within UAD ensembles?
	\item \textbf{RQ2}: Between local and global explainability paradigms, which technique offers a more promising proxy for assessing model complementarity?
	\item \textbf{RQ3}: How does individual model performance skew unsupervised diversity evaluation, and how does feature dimensionality ($d \le 10$ vs.\ $d > 10$) affect the effectiveness of explanation-based versus output-based diversity?
\end{itemize}

Before addressing these core questions, this section presents the experimental setup. We detail the implementation details, the datasets considered, and the baseline performance of the individual anomaly detectors.

\subsection{Implementation Details}

In the experiments, we used 14 UAD algorithms spanning multiple learning paradigms. This includes classical statistical and distance-based methods (KNN~\cite{ramaswamy2000efficient}, LOF~\cite{breunig2000lof}, IForest~\cite{liu2008isolation}, PCA~\cite{shyu2003novel}, CBLOF~\cite{he2003discovering}, LODA~\cite{pevny2016loda}, HBOS~\cite{goldstein2012histogram}, MCD~\cite{hardin2004outlier}, OCSVM~\cite{scholkopf1999support}, GMM~\cite{aggarwal2016outlier}, COPOD~\cite{li2020copod}, and ECOD~\cite{li2022ecod}), as well as deep representation learning architectures (autoencoder~\cite{sakurada2014anomaly} and DeepSVDD~\cite{ruff2018deep}). For the implementation of each model, the Python library PyOD~\cite{zhao2019pyod} (v2.0.5) was used. The hyperparameters defined by the authors of each model were retained, and no indication of the percentage of anomalies was provided for any dataset. Regarding the explainability component, we approximated SHAP using the model-agnostic KernelSHAP algorithm implemented in the Python package \texttt{shap}~\cite{lundberg2017unified} (v0.48.0). The choice of KernelSHAP was necessary to ensure a unified explanation framework across our diverse algorithms. Furthermore, because evaluating KernelSHAP over the entire training set is computationally prohibitive, the background dataset was approximated using $k$-means clustering with $k=50$ centroids. For LIME, we used the \texttt{lime} Python package~\cite{ribeiro2016should} (v0.2.0.1). Because LIME was used to explain anomaly detector scores, the explainer was configured in regression mode. For PD and ALE, we computed the global feature effects using the \texttt{alibi} Python library~\cite{alibi} (v0.9.6) with the default parameters.

To further strengthen the robustness of our findings, each dataset was randomly partitioned into an 80\% training set and a 20\% test set across five independent iterations. Consequently, all results presented in this study are averaged over these five splits. The random seed for each split was set equal to the iteration index to ensure reproducibility. The source code used in the experiments is available on GitHub\footnote{https://github.com/jordanlv/XAI-Diversity-for-UAD}.

In our experiments, we use ground-truth labels as an offline Oracle to empirically validate the correlation between our XAI diversity metrics and true ensemble performance, as well as to compute performance-controlled partial correlations in Section~\ref{sec:divperftradeoff}.

To prevent any data leakage, our experimental protocol strictly isolates training, ensemble selection, and evaluation. Base detectors are trained solely on the unlabeled 80\% training split. All explainability computations (KernelSHAP background data, LIME perturbations, and ALE/PD grids) and diversity matrices are generated strictly from this training split without access to ground-truth labels. The held-out 20\% test split and true labels are reserved exclusively for the final performance evaluation of the ensembles.

\subsection{Datasets Considered}
\label{sec:datasets}
To construct our benchmark, we initially ran all tabular datasets from the ADBench benchmark~\cite{han2022adbench} across the 14 anomaly detection models and the four explainability methods across the five 80\%/20\% splits. All models were trained using the default hyperparameter settings from ADBench. Because computing explainability methods (particularly KernelSHAP and LIME) over multiple splits is computationally demanding, we retained the 32 datasets that completed execution in under 10 days on a dedicated 24-CPU partition.

Among these 32 completed datasets, we excluded degenerate cases where detectors failed entirely or showed performance saturation, retaining 23 real-world datasets ($0.20 \le \overline{\mathrm{AUCPR}} \le 0.95$ and a best individual detector AUCPR of at least $1.5\rho$, where $\rho$ is the anomaly ratio). We apply this filter to avoid cases where measuring the link between diversity and performance is not meaningful. When $\overline{\mathrm{AUCPR}} > 0.95$, almost all models already reach near-perfect scores, so ensemble performance barely varies and combining models brings little benefit. When $\overline{\mathrm{AUCPR}} < 0.20$, most detectors fail and their scores and explanations mainly reflect noise. In addition, because a random detector achieves an expected AUCPR equal to the anomaly ratio $\rho$, datasets with a high anomaly rate can exceed $\overline{\mathrm{AUCPR}} = 0.20$ even when models perform close to random; requiring at least one detector to reach $1.5\rho$ ensures that anomalies are detectable on the dataset. Among the 9 excluded real datasets, 6 were below $0.20$ and 3 failed the $1.5\rho$ rule. This filter is only used offline to build a clean evaluation benchmark and is not part of the unsupervised method at test time. These datasets span diverse domains and dimensionalities ($3 \le d \le 166$), indexed from \textit{01} to \textit{23}.

To expand our benchmark and study diversity across controlled anomaly types, we further generated four synthetic variants from each of the 23 real datasets. We adopted the synthetic generation methodology from ADBench~\cite{han2022adbench}. A Gaussian Mixture Model (GMM) is fitted to the normal instances of each base dataset to preserve its underlying distribution. Four anomaly types are then injected: local anomalies (generated near normal clusters by scaling covariance), cluster anomalies (grouped outlier micro-clusters), global anomalies (points uniformly distributed outside the normal data range), and dependency anomalies (breaking feature correlations while preserving marginal distributions via copulas).

Applying the same performance filter to the $23 \times 4 = 92$ synthetic variants retained 57 valid synthetic datasets (16 excluded below $0.20$, 13 above $0.95$, and 6 below $1.5\rho$): 21 cluster, 20 local, 12 global, and 4 dependency variants. In total, our benchmark comprises 80 datasets (23 real and 57 synthetic). We partition them at $d = 10$ into a low-dimensional regime ($d \le 10, n = 35$) and a high-dimensional regime ($d > 10, n = 45$). Table~\ref{tab:datasets} summarizes the dataset characteristics. A detailed analysis of their structural diversity, including feature correlations and distribution shapes, is provided in \ref{app:dataset_diversity}, showing that the datasets remain diverse and representative of real-world scenarios.

\begin{table}[htb!]
	\centering
	\caption{Description of the 80 selected ADBench datasets used: 23 real-world base datasets (ordered by increasing feature dimensionality $d$, indexed 01--23) and their 57 selected synthetic variants across the four ADBench anomaly modes (C: cluster, L: local, G: global, D: dependency). The horizontal line separates the low-dimensional regime ($d \le 10$, $n = 35$) from the high-dimensional regime ($d > 10$, $n = 45$). $\overline{\mathrm{AUCPR}}$ denotes the mean individual AUCPR across the 14 base detectors on the real dataset.}

	\footnotesize
	\resizebox{\textwidth}{!}{%
		\begin{tabular}{llcccccl}
			\toprule
			Code                                                   & Name                                                                                              & \# Samples                                         & \# Features ($d$) & \# Anomaly (\%) & $\overline{\mathrm{AUCPR}}$ & Selected Syn.\ Modes & Category      \\
			\midrule
			01                                                     & smtp                                                                                              & 95{,}156                                           & 3                 & 30 (0.03)       & 0.29                        & C, G (2/4)           & Cybersecurity \\
			02                                                     & mammography                                                                                       & 11{,}183                                           & 6                 & 260 (2.32)      & 0.21                        & C, G (2/4)           & Healthcare    \\
			03                                                     & annthyroid                                                                                        & 7{,}200                                            & 6                 & 534 (7.42)      & 0.23                        & C, L, G (3/4)        & Healthcare    \\
			04                                                     & thyroid                                                                                           & 3{,}772                                            & 6                 & 93 (2.47)       & 0.41                        & C, G (2/4)           & Healthcare    \\
			05                                                     & Pima                                                                                              & 768                                                & 8                 & 268 (34.90)     & 0.49                        & C, L (2/4)           & Healthcare    \\
			06                                                     & Stamps                                                                                            & 340                                                & 9                 & 31 (9.12)       & 0.46                        & C, L, G (3/4)        & Document      \\
			07                                                     & WBC                                                                                               & 223                                                & 9                 & 10 (4.48)       & 0.80                        & C, L, G (3/4)        & Healthcare    \\
			08                                                     & breastw                                                                                           & 683                                                & 9                 & 239 (34.99)     & 0.90                        & C, L, G (3/4)        & Healthcare    \\
			09                                                     & PageBlocks                                                                                        & 5{,}393                                            & 10                & 510 (9.46)      & 0.49                        & C, L, G (3/4)        & Document      \\
			10                                                     & magic.gamma                                                                                       & 19{,}020                                           & 10                & 6{,}688 (35.16) & 0.61                        & C, L (2/4)           & Physics       \\
			\midrule
			11                                                     & vowels                                                                                            & 1{,}456                                            & 12                & 50 (3.43)       & 0.27                        & L (1/4)              & Linguistics   \\
			12                                                     & wine                                                                                              & 129                                                & 13                & 10 (7.75)       & 0.36                        & C, L, G, D (4/4)     & Chemistry     \\
			13                                                     & Lymphography                                                                                      & 148                                                & 18                & 6 (4.05)        & 0.92                        & L, G (2/4)           & Healthcare    \\
			14                                                     & Hepatitis                                                                                         & 80                                                 & 19                & 13 (16.25)      & 0.53                        & C, L, D (3/4)        & Healthcare    \\
			15                                                     & Cardiotocography                                                                                  & 2{,}114                                            & 21                & 466 (22.04)     & 0.37                        & C, L, D (3/4)        & Healthcare    \\
			16                                                     & cardio                                                                                            & 1{,}831                                            & 21                & 176 (9.61)      & 0.49                        & C, L (2/4)           & Healthcare    \\
			17                                                     & fault                                                                                             & 1{,}941                                            & 27                & 673 (34.67)     & 0.41                        & C, L (2/4)           & Industrial    \\
			18                                                     & WDBC                                                                                              & 367                                                & 30                & 10 (2.72)       & 0.64                        & C, L (2/4)           & Healthcare    \\
			19                                                     & Ionosphere                                                                                        & 351                                                & 32                & 126 (35.90)     & 0.80                        & C, L, G (3/4)        & Radar         \\
			20                                                     & WPBC                                                                                              & 198                                                & 33                & 47 (23.74)      & 0.32                        & C, L, D (3/4)        & Healthcare    \\
			21                                                     & satellite                                                                                         & 6{,}435                                            & 36                & 2{,}036 (31.64) & 0.60                        & C, L (2/4)           & Earth Obs.    \\
			22                                                     & satimage-2                                                                                        & 5{,}803                                            & 36                & 71 (1.22)       & 0.70                        & C, L, G (3/4)        & Earth Obs.    \\
			23                                                     & musk                                                                                              & 3{,}062                                            & 166               & 97 (3.17)       & 0.68                        & C, L (2/4)           & Chemistry     \\
			\midrule
			\multicolumn{2}{l}{\textbf{Total Selected ($n = 80$)}} & \multicolumn{4}{l}{\textbf{23 Real + 57 Synthetic} ($d \le 10$: $n = 35$ $|$ $d > 10$: $n = 45$)} & \multicolumn{2}{l}{\textbf{21 C, 20 L, 12 G, 4 D}}                                                                                                            \\
			\bottomrule
		\end{tabular}%
	}

	\label{tab:datasets}
\end{table}

\subsection{Evaluation of Models}

\begin{figure}[!htb]
	\centering
	\includegraphics[width=0.92\textwidth]{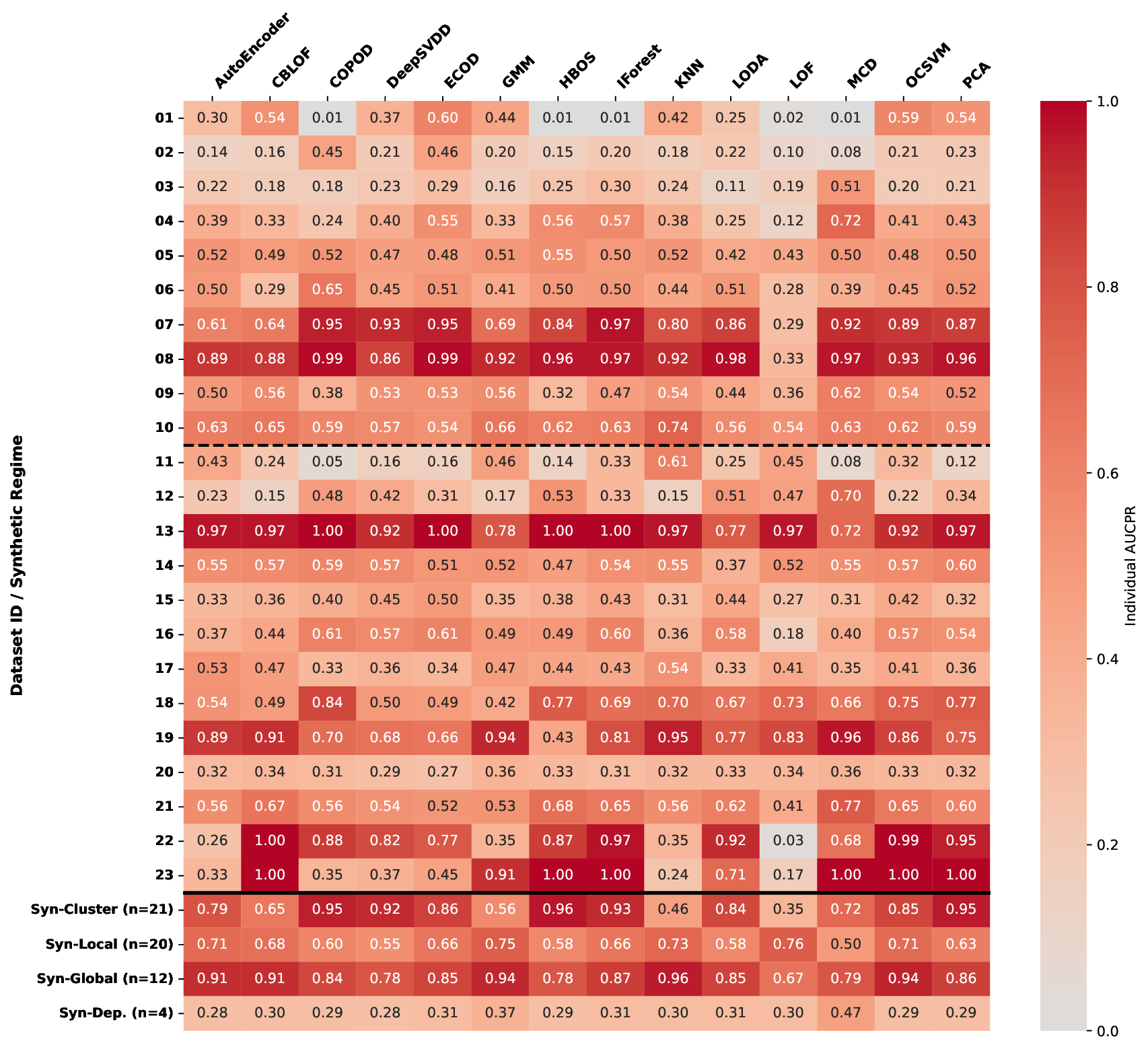}
	\caption{Individual AUCPR of each model across the 23 real ADBench datasets (01--23, ordered by feature dimensionality $d$) and the average AUCPR across datasets for each of the four synthetic anomaly types (bottom rows, $n = 57$). The dashed line separates the low-dimensional ($d \le 10$) and high-dimensional ($d > 10$) real datasets; the solid line separates real datasets from the synthetic averages.}
	\label{fig:indivperf}
\end{figure}

We first evaluate the individual performance of each model across the selected datasets. Given the inherent class imbalance within these datasets, we use the Area Under the Precision-Recall Curve (AUCPR) as our evaluation metric. Figure~\ref{fig:indivperf} illustrates the AUCPR for each model across all 23 real datasets, alongside the average performance across datasets for each of the four synthetic anomaly types (\textit{Syn-Cluster}, \textit{Syn-Local}, \textit{Syn-Global}, and \textit{Syn-Dep.}). Exact numerical values are provided in Table~\ref{tab:indivperf} (\ref{sec:appindivperf}).

These results corroborate the \textit{no free lunch} theorem within our experimental context, as no single model outperforms the rest across all datasets. For instance, while MCD achieves the highest AUCPR on dataset \textit{04}, it performs the worst on dataset \textit{02}, where ECOD shows better results. Furthermore, the variance in model performance differs significantly depending on the dataset. Datasets such as \textit{05}, \textit{10}, and \textit{20} yield relatively consistent results across all models. In contrast, datasets like \textit{07}, \textit{11}, \textit{22}, and \textit{23} exhibit high performance variability. Dataset \textit{08} is particularly notable, where LOF is the only algorithm yielding a severely suboptimal AUCPR (0.33), while all others reach at least 0.86. Crucially, the synthetic averages at the bottom of Figure~\ref{fig:indivperf} reveal the structural origin of this phenomenon: on clustered anomalies (\textit{Syn-Cluster}), global and subspace detectors (HBOS at $0.96$, COPOD and PCA at $0.95$, IForest at $0.93$) accurately detect the outlier clusters, whereas local neighborhood detectors suffer from masking and fail severely (LOF at $0.35$ and KNN at $0.46$). Conversely, on local anomalies (\textit{Syn-Local}), LOF ($0.76$) and KNN ($0.73$) achieve the strongest performance while global parametric detectors such as MCD ($0.50$) underperform.

These performance disparities highlight the practical value of ensemble learning, especially when ground-truth labels are difficult, expensive, or even impossible to produce. In datasets characterized by high variance in performance across the different base models, relying on a single, easily trainable algorithm is risky, as it may result in selecting a severe underperformer (as seen with LOF on dataset \textit{08}). Conversely, for low-variance datasets, an ensemble approach tends to average out individual performance. While a naive ensemble may not be perfectly optimized, this averaging effect mitigates the risk of deploying a failing model. However, avoiding weak detectors without ground-truth labels is difficult for unsupervised diversity criteria. Rather than proposing a diversity-only selection algorithm, the remainder of this paper analyzes how diversity behaves in UAD: Section~\ref{sec:impactofxai} explains why maximizing diversity alone fails when poor models are present, while Section~\ref{sec:divperftradeoff} identifies which XAI metrics remain reliable once individual model performance is controlled, providing a basis for pairing XAI diversity with an unsupervised performance estimator.

\section{Impact of Explainability on Ensemble Diversity}
\label{sec:impactofxai}

Having established the baseline capabilities of the individual algorithms, this section addresses the core theoretical focus of our study (\textbf{RQ1} and \textbf{RQ2}): the relationship between explainability-guided diversity and ensemble performance. We first analyze the statistical correlation between the various similarity matrices proposed in Section~\ref{sec:methodo} to understand how different the explainability metrics are. Then, we evaluate how maximizing this explainability-guided diversity directly impacts the predictive performance of the resulting ensembles in a purely unsupervised setting, before controlling for individual model performance and analyzing dimensionality regimes and computational cost in Section~\ref{sec:divperftradeoff}.

\subsection{Correlation Between Similarity Matrices}
\label{sec:corrsimmat}

\begin{figure}[!htb]
	\centering
	\includegraphics[width=\textwidth]{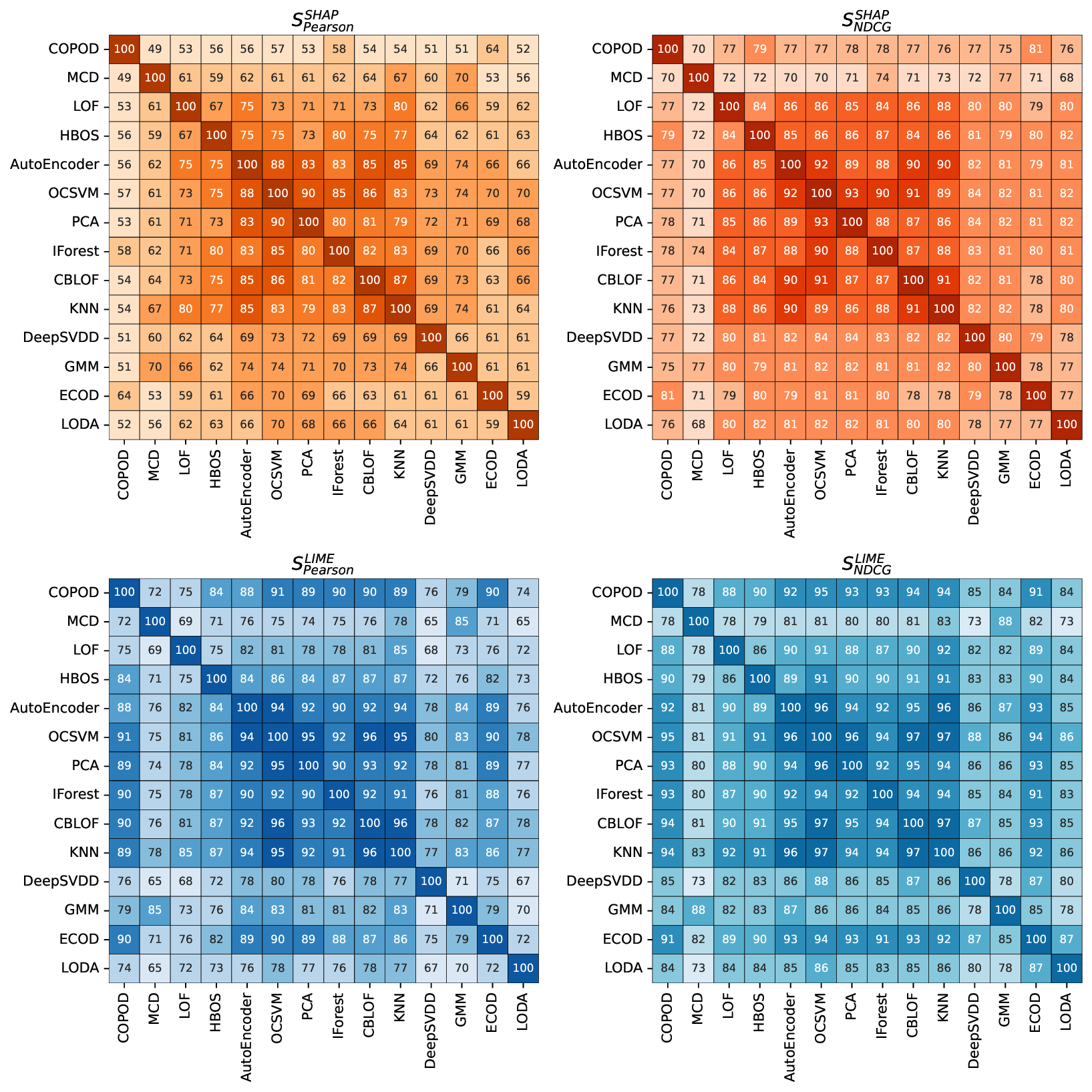}
	\caption{Mean similarity matrices ($\times10^2$) for anomaly detectors based on local explainability methods (SHAP and LIME), evaluated using Pearson correlation and NDCG.}
	\label{fig:matricelocales}
\end{figure}

\begin{figure}[!htb]
	\centering
	\includegraphics[width=0.8\textwidth]{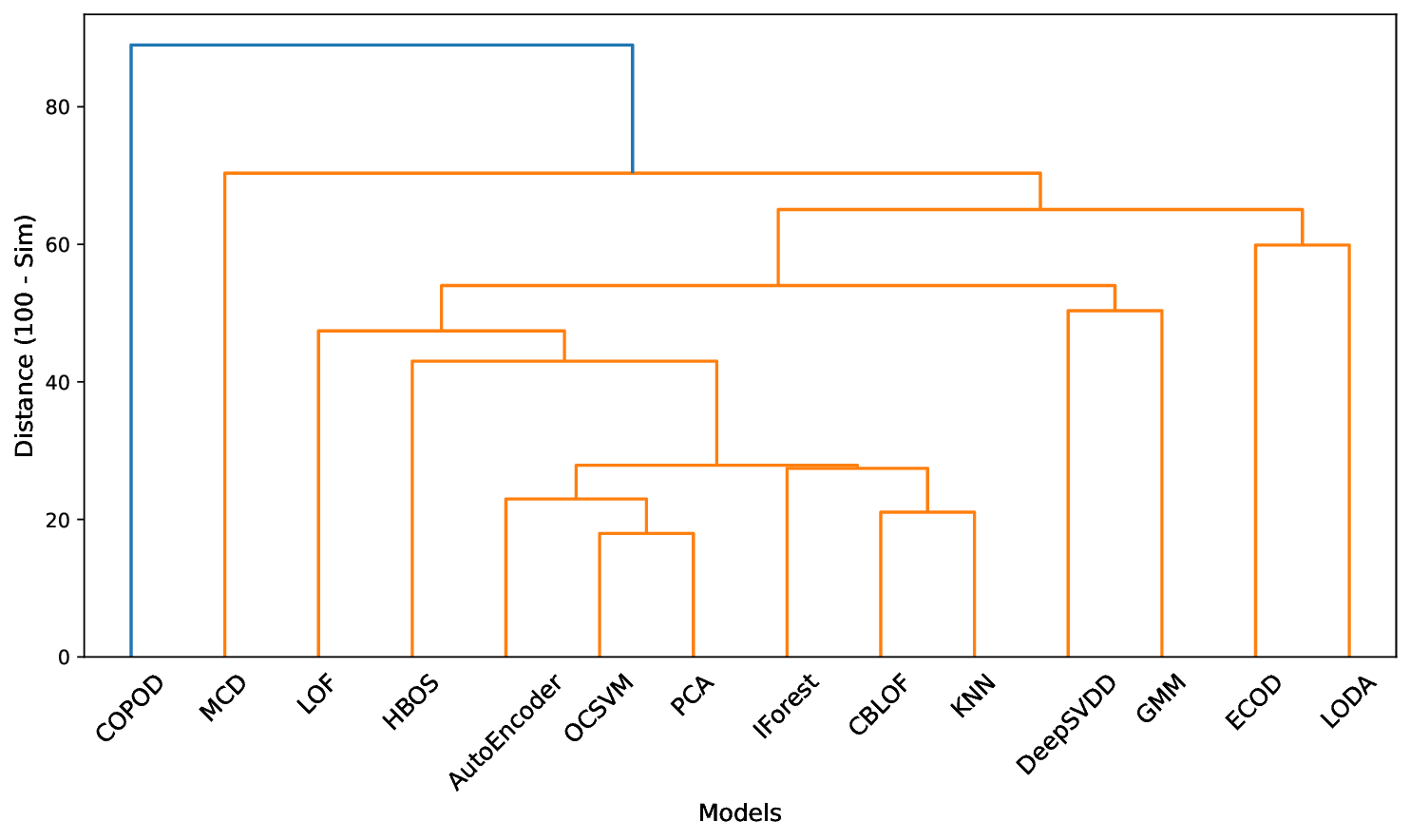}
	\caption{Dendrogram based on $S^{\mathrm{SHAP}}_{\mathrm{Pearson}}$ used to order the models across all similarity matrices.}
	\label{fig:dendo}
\end{figure}

We computed eight similarity matrices to evaluate the pairwise diversity between detectors. Figure~\ref{fig:matricelocales} presents the mean similarities across all datasets for detectors based on local explainability. To facilitate visual comparison, we first performed hierarchical clustering on the $S_{\mathrm{Pearson}}^{\mathrm{SHAP}}$ correlation matrix using $D_{\mathrm{Pearson}}^{\mathrm{SHAP}}$ to generate the dendrogram presented in Figure~\ref{fig:dendo}. We then applied this resulting structural order across all four matrices.

Visually, the matrices presented in Figure~\ref{fig:matricelocales} group naturally by the explanation method used: $S_{\mathrm{Pearson}}^{\mathrm{SHAP}}$ closely resembles $S_{\mathrm{NDCG}}^{\mathrm{SHAP}}$, while the $S_{\mathrm{Pearson}}^{\mathrm{LIME}}$ patterns align with $S_{\mathrm{NDCG}}^{\mathrm{LIME}}$. Furthermore, the structural hierarchy revealed by the dendrogram in Figure~\ref{fig:dendo} highlights the emergence of two primary detector families. The first family consists of probabilistic models (ECOD and COPOD). The second, central family further divides into two sub-groups: distance and density-based models (KNN, CBLOF) and encoding-based models (PCA, OCSVM, and autoencoder). Notably, this dendrogram reveals that under the $S^{\mathrm{SHAP}}_{\mathrm{Pearson}}$ metric, models expected to be similar due to shared theoretical assumptions (such as LOF and CBLOF) can exhibit divergent explanatory behaviors.

While $S_{\mathrm{Pearson}}^{\mathrm{LIME}}$ yields similar clusters to $S_{\mathrm{Pearson}}^{\mathrm{SHAP}}$, differences arise in the discriminative power of the explanation methods. The similarity metrics based on SHAP exhibit a consistently higher variance compared to their LIME counterparts. For instance, $S_{\mathrm{Pearson}}^{\mathrm{SHAP}}$ demonstrates a standard deviation of $\sigma \approx 9.81$, whereas $S_{\mathrm{Pearson}}^{\mathrm{LIME}}$ is significantly more concentrated ($\sigma \approx 7.89$). This discriminative advantage is also present in the rank-based similarities ($S_{\mathrm{NDCG}}^{\mathrm{SHAP}}$ $\sigma \approx 5.65$ vs. $S_{\mathrm{NDCG}}^{\mathrm{LIME}}$ $\sigma \approx 5.57$, and $\sigma \approx 7.32$ vs. $6.24$ across the full matrices). While a broader spread could theoretically reflect estimator noise, we confirm in Section~\ref{sec:divandperf} that this wider dynamic range represents a better discriminative capacity: SHAP-based diversity reliably correlates with ensemble performance improvements, whereas LIME's compressed values suffer from perturbation instability.

\begin{figure}[!htb]
	\centering
	\includegraphics[width=\textwidth]{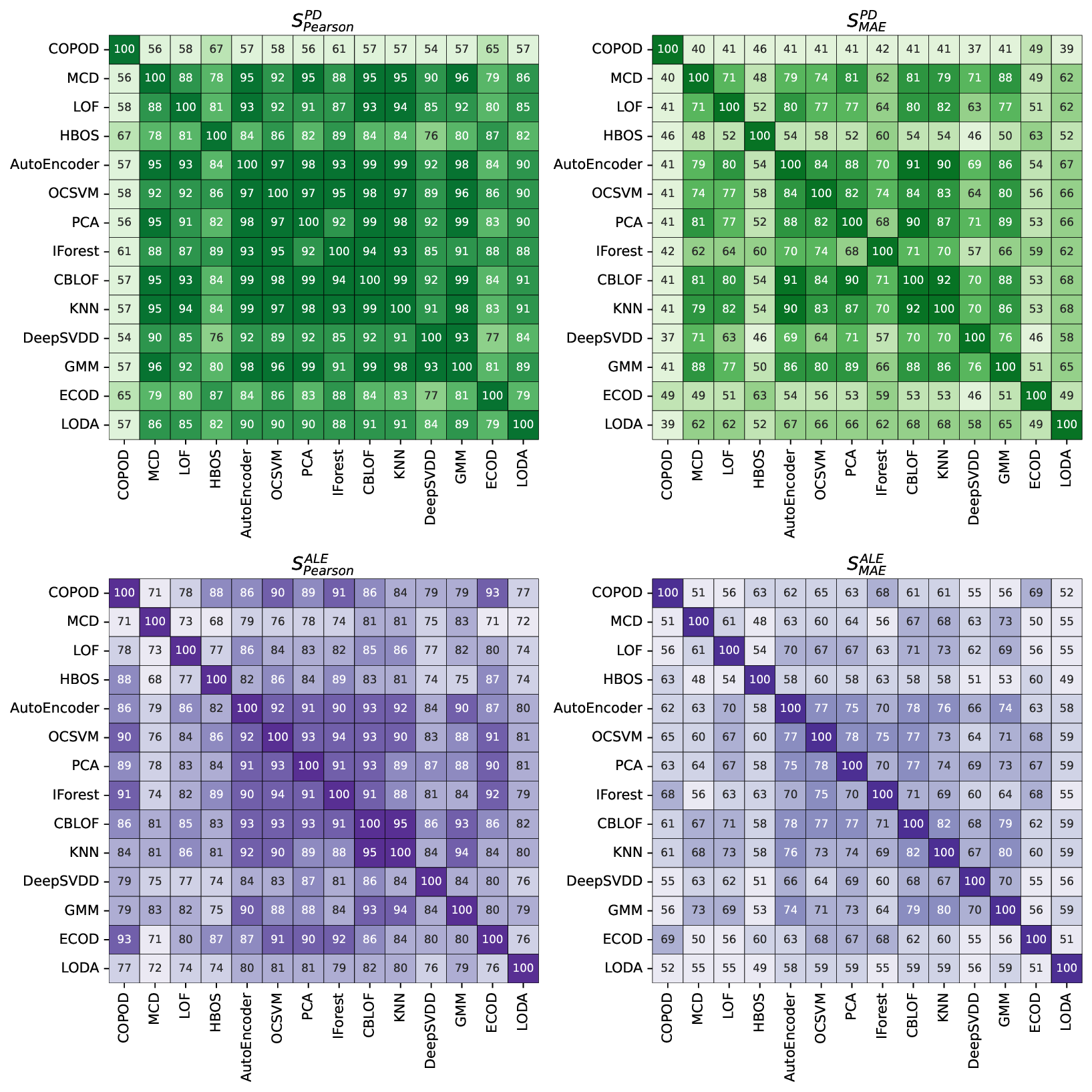}
	\caption{Mean similarity matrices ($\times10^2$) for anomaly detectors based on global explainability methods (PD and ALE), evaluated using Pearson correlation and MAE.}
	\label{fig:matriceglobales}
\end{figure}

As shown in Figure~\ref{fig:matriceglobales}, similarity matrices based on global explanations also effectively capture ensemble diversity. The Pearson-based global matrices ($S_{\mathrm{Pearson}}^{\mathrm{PD}}$ and $S_{\mathrm{Pearson}}^{\mathrm{ALE}}$) are highly consistent both with each other and with the local explainability matrices, confirming the stability of the identified model families. Furthermore, because our MAE formulation (Equation~\ref{eq:MAE}) normalizes each feature curve by its standard deviation prior to computing point-wise $L_1$ differences, the two MAE-based matrices ($S_{\mathrm{MAE}}^{\mathrm{PD}}$ and $S_{\mathrm{MAE}}^{\mathrm{ALE}}$) are invariant to raw anomaly score scaling and preserve the same structural model families as their Pearson counterparts, with ALE exhibiting sharper contrast between detector clusters than PD.

We computed their pairwise correlations using the Mantel test with $100{,}000$ permutations~\cite{mantel1967detection} to quantify the alignment between the diversity matrices. The Mantel coefficient is calculated as the Pearson correlation between the upper triangular elements of the matrices, with statistical significance established via permutation testing (by permuting the rows and columns of the $14 \times 14$ matrices together, which accounts for the dependence between pairs sharing a model). Specifically, the Mantel test is applied to the corresponding dissimilarity matrices $D$. To control for multiple testing across the 28 pairs, we report Benjamini--Hochberg FDR~\mbox{\cite{benjamini1995controlling}} $q$-values alongside Holm adjustments~\mbox{\cite{holm1979simple}} and 95\% bootstrap confidence intervals in Table~\mbox{\ref{tab:mantel_stats_full}} (\mbox{\ref{sec:mantel_details}}).

\begin{figure}[!htb]
	\centering
	\includegraphics[width=0.7\textwidth]{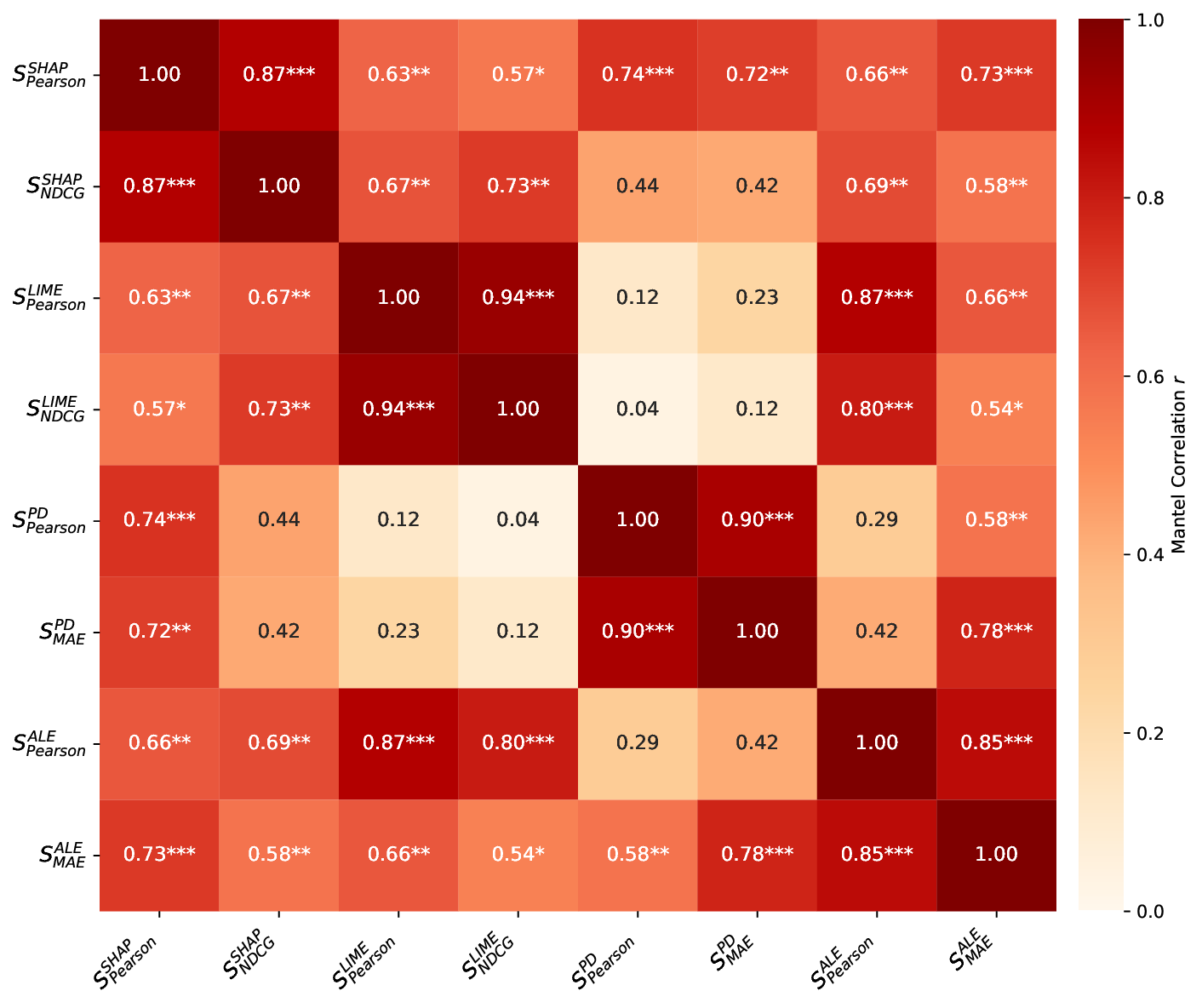}

	\caption{Mantel test correlation matrix across the eight model-diversity distance matrices ($100{,}000$ permutations). Values report Mantel's $r$ with permutation significance ($^{***}p < 0.001$, $^{**}p < 0.01$, $^{*}p < 0.05$; all starred correlations satisfy Benjamini--Hochberg FDR $q < 0.05$). Complete pairwise statistics and confidence intervals are reported in Table~\ref{tab:mantel_stats_full}.}
	\label{fig:corr}

\end{figure}

As illustrated in Figure~\ref{fig:corr}, local explainability methods show strong internal correlations corresponding to large effect sizes ($r \ge 0.50$): diversity matrices derived from SHAP are highly correlated with each other ($r = 0.87$, $p < 10^{-4}$), and the same is true for LIME ($r = 0.94$, $p < 10^{-4}$). Furthermore, SHAP and LIME matrices exhibit moderate to high correlations ranging from $0.57$ to $0.73$, with all starred comparisons remaining statistically significant after FDR correction ($q_{\mathrm{FDR}} \le 0.0204$). This suggests that while changing the evaluation metric within a single XAI method preserves consistent model diversity, changing the XAI method itself introduces fundamentally distinct diversity. Regarding global methods, standardizing the functional curves produces strong internal consistency between Pearson and MAE within each method: $S_{\mathrm{Pearson}}^{\mathrm{PD}}$ and $S_{\mathrm{MAE}}^{\mathrm{PD}}$ achieve $r = 0.90$ ($p < 10^{-4}$), $S_{\mathrm{Pearson}}^{\mathrm{ALE}}$ and $S_{\mathrm{MAE}}^{\mathrm{ALE}}$ achieve $r = 0.85$ ($p < 10^{-4}$), and the two standardized MAE matrices correlate strongly with each other ($r = 0.78$, $p < 10^{-4}$). Crucially, both ALE metrics ($S_{\mathrm{Pearson}}^{\mathrm{ALE}}$ and $S_{\mathrm{MAE}}^{\mathrm{ALE}}$) correlate significantly with all four local SHAP and LIME matrices ($r \in [0.54, 0.87]$, all $q_{\mathrm{FDR}} \le 0.0193$). In contrast, while PD correlates strongly with $S_{\mathrm{Pearson}}^{\mathrm{SHAP}}$ ($r = 0.74$ for Pearson and $r = 0.72$ for MAE, $q_{\mathrm{FDR}} \le 0.0022$), both $S_{\mathrm{Pearson}}^{\mathrm{PD}}$ and $S_{\mathrm{MAE}}^{\mathrm{PD}}$ display weak, non-significant correlations with LIME ($r \in [0.04, 0.23]$, all $q_{\mathrm{FDR}} \ge 0.3969$) and moderate, non-significant correlations with $S_{\mathrm{NDCG}}^{\mathrm{SHAP}}$ ($r \in [0.42, 0.44]$, $q_{\mathrm{FDR}} \ge 0.0775$), reflecting how PD's marginal independence assumption diverges from local explanations under feature collinearity.

\subsection{Diversity and Performance}
\label{sec:divandperf}

We use the diversity matrices $D$ to evaluate and compare the eight diversity metrics. In addition, building upon our previous benchmark~\cite{levy2026analyzing}, we benchmark these metrics against two conventional non-XAI baselines: Pearson correlation on raw anomaly scores ($D_{\mathrm{Pearson}}^{\mathrm{Scores}}$) and Jaccard distance on binary predictions ($D_{\mathrm{Jaccard}}^{\mathrm{Pred}}$). Including these baselines allows us to directly evaluate whether projecting detector behavior into explanation spaces provides tangible incremental value over traditional, score-level diversity.

We generated all possible ensembles of size $k=3$ from our pool of 14 base models, resulting in 364 unique combinations. We selected an ensemble size of three because it is the minimal configuration necessary to enable consensus mechanisms (\textit{e.g.}, breaking ties in voting). Furthermore, keeping the ensemble small ensures the generated combinations remain highly distinct from one another. We note that these 364 ensembles share base models and are combinatorially dependent. They serve as the exhaustive search space for each dataset rather than independent statistical samples, which is why our primary hypothesis tests are conducted across the 80 benchmark datasets (treating the 23 real datasets and 57 synthetic variants as separate dataset-level observations). Because synthetic variants share parent normal distributions with their base datasets, we also provide a sensitivity analysis grouped at the level of the 23 independent parent datasets in \ref{sec:app_real_blocks} (Table~\ref{tab:partial_correlations_23}).

To compute the final AUCPR for each ensemble, we aggregated the base predictions using a rank-based function, a method we previously demonstrated to outperform classical score combinations~\cite{levy2026analyzing}; \ref{sec:app_aggregation} (Table~\ref{tab:agg_robustness}) shows that our XAI findings also hold under normalized score averaging (\textit{MinMax-Mean} and \textit{Z-Mean}). We then calculated the correlation between the ensemble's performance and the sum of the pairwise distances of its constituent models for each matrix. A positive correlation indicates that selecting models further apart in the diversity matrix leads to better ensemble performance, whereas a negative correlation suggests that combining more similar models is preferable. For each dataset, similarity matrices, individual AUCPRs, and ensemble AUCPRs are first averaged across the 5 experimental splits before computing the dataset-level correlation. Consequently, the standard deviations reported in the summary correlation tables (Tables~\ref{tab:comparison_baselines} and~\ref{tab:partial_correlations}) represent variability across datasets only, not across splits.

\begin{figure}[!htb]
	\centering
	\includegraphics[width=0.95\textwidth]{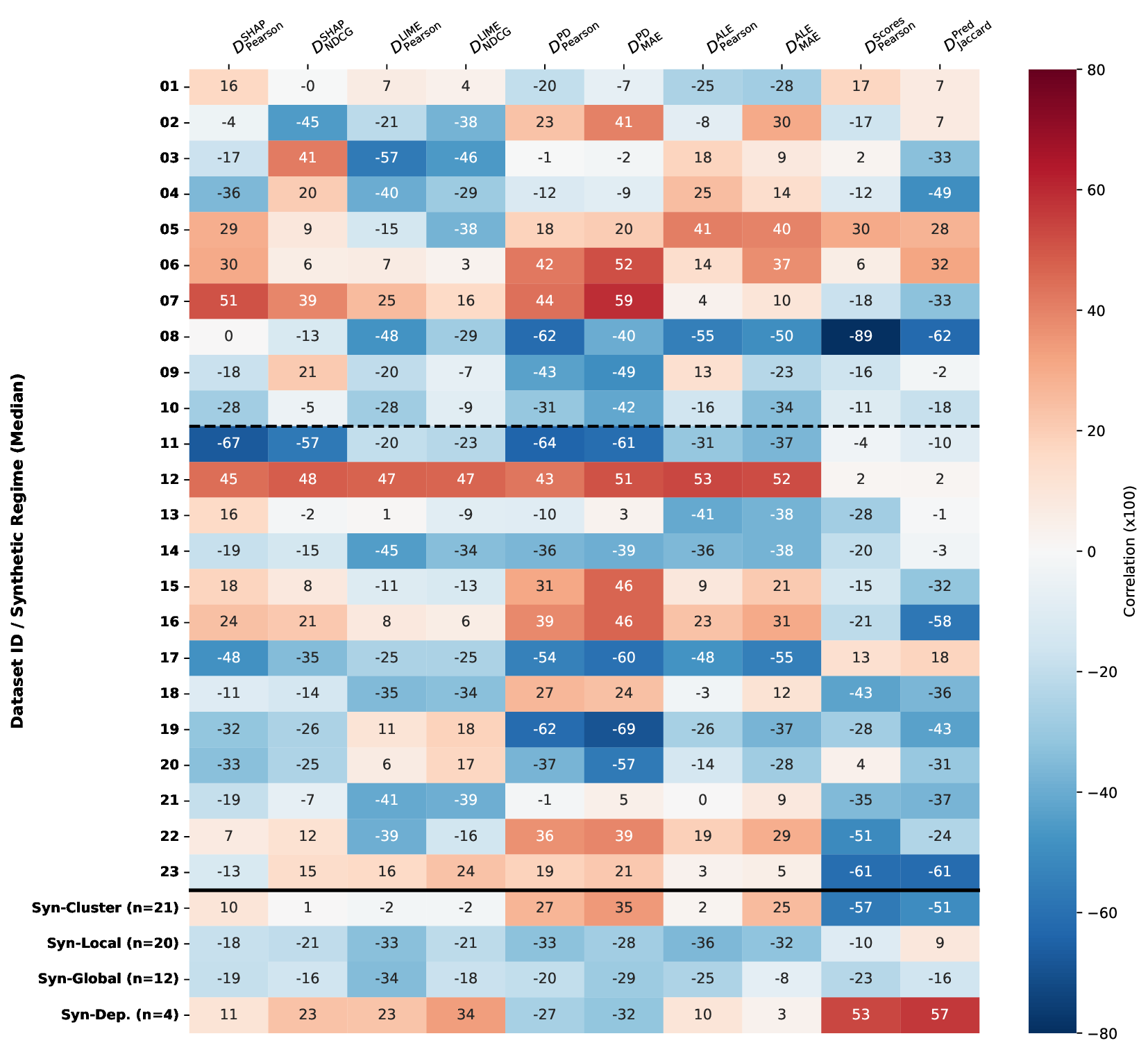}
	\caption{Purely unsupervised raw correlation ($\times 10^2$) between ensemble diversity and AUCPR across the 23 real ADBench datasets (01--23, ordered by feature dimensionality $d$) and the median correlation across datasets for each of the four synthetic anomaly types (bottom rows, $n = 57$), evaluated across local XAI metrics, global XAI metrics, and conventional output baselines ($D_{\mathrm{Pearson}}^{\mathrm{Scores}}$ and $D_{\mathrm{Jaccard}}^{\mathrm{Pred}}$).}
	\label{fig:corr_perf_div}
\end{figure}

Figure~\ref{fig:corr_perf_div} and Table~\ref{tab:comparison_baselines} present the purely unsupervised raw correlation between ensemble performance and diversity across the eight XAI metrics and the two output baselines across the 80 datasets. Overall, increasing diversity without controlling for individual model performance is not reliably beneficial. Across the 80 datasets, every metric exhibits a negative global mean correlation, and only $D_{\mathrm{MAE}}^{\mathrm{PD}}$ ($42/80$) and $D_{\mathrm{Pearson}}^{\mathrm{PD}}$ ($41/80$) achieve positive correlations on more than half of the benchmark. This behavior is intuitive. In anomaly detection, there is essentially one way to be right (identifying the true anomalies) and many ways to be wrong (flagging arbitrary normal instances). When individual performance is unknown, good detectors naturally converge toward similar predictions, whereas weak detectors fail in different ways and appear diverse. Consequently, selecting similar models is often safer when individual performance is unknown. Conversely, as we show in Section~\ref{sec:divperftradeoff}, once individual performance is controlled, higher diversity becomes consistently beneficial.

\begin{table}[!htb]
	\centering
	\caption{Summary comparison of purely unsupervised raw correlations ($\times 10^2$) between explanation-based diversity metrics and conventional output baselines across the 80 selected ADBench datasets (23 real and 57 synthetic). Win rates indicate the proportion of datasets where the metric achieves a higher correlation with ensemble AUCPR than the respective baseline (with the average percentage-point margin in parentheses). Mean $\pm$ Std values are computed across the $n = 80$ datasets after averaging similarity matrices and AUCPR over the 5 splits, so the reported standard deviations reflect cross-dataset variability only.}
	\label{tab:comparison_baselines}

	\resizebox{0.92\textwidth}{!}{%
		\begin{tabular}{lccccc}
			\toprule
			\textbf{Diversity Metric}                & \textbf{Mean $\pm$ Std}    & \textbf{Median}  & \textbf{Positive ($>0$)} & \textbf{Win vs.\ $D_{\mathrm{Pearson}}^{\mathrm{Scores}}$} & \textbf{Win vs.\ $D_{\mathrm{Jaccard}}^{\mathrm{Pred}}$} \\
			\midrule
			\multicolumn{6}{l}{\textit{Local Explainability}}                                                                                                                                                                                           \\
			$D_{\mathrm{Pearson}}^{\mathrm{SHAP}}$   & $-4.97 \pm 27.10$          & $-6.87$          & $34 / 80$                & $48 / 80$ ($+18.8$)                                        & $\mathbf{48 / 80}$ ($+13.9$)                             \\
			$D_{\mathrm{NDCG}}^{\mathrm{SHAP}}$      & $-9.39 \pm 28.49$          & $-6.89$          & $32 / 80$                & $\mathbf{50 / 80}$ ($+14.3$)                               & $46 / 80$ ($+9.4$)                                       \\
			$D_{\mathrm{Pearson}}^{\mathrm{LIME}}$   & $-13.31 \pm 33.04$         & $-14.11$         & $29 / 80$                & $46 / 80$ ($+10.4$)                                        & $39 / 80$ ($+5.5$)                                       \\
			$D_{\mathrm{NDCG}}^{\mathrm{LIME}}$      & $-11.86 \pm 29.44$         & $-12.16$         & $26 / 80$                & $49 / 80$ ($+11.9$)                                        & $45 / 80$ ($+7.0$)                                       \\
			\midrule
			\multicolumn{6}{l}{\textit{Global Explainability}}                                                                                                                                                                                          \\
			$D_{\mathrm{Pearson}}^{\mathrm{PD}}$     & $-4.56 \pm 35.30$          & $\mathbf{+6.15}$ & $41 / 80$                & $47 / 80$ ($+19.2$)                                        & $45 / 80$ ($+14.3$)                                      \\
			$D_{\mathrm{MAE}}^{\mathrm{PD}}$         & $\mathbf{-1.52 \pm 39.28}$ & $+3.26$          & $\mathbf{42 / 80}$       & $48 / 80$ ($+22.2$)                                        & $47 / 80$ ($+17.3$)                                      \\
			$D_{\mathrm{Pearson}}^{\mathrm{ALE}}$    & $-13.62 \pm 35.29$         & $-14.26$         & $34 / 80$                & $46 / 80$ ($+10.1$)                                        & $44 / 80$ ($+5.2$)                                       \\
			$D_{\mathrm{MAE}}^{\mathrm{ALE}}$        & $-5.61 \pm 33.72$          & $-2.12$          & $37 / 80$                & $49 / 80$ ($+18.1$)                                        & $47 / 80$ ($+13.2$)                                      \\
			\midrule
			\multicolumn{6}{l}{\textit{Baselines}}                                                                                                                                                                                                      \\
			$D_{\mathrm{Pearson}}^{\mathrm{Scores}}$ & $-23.73 \pm 45.51$         & $-26.22$         & $22 / 80$                & ---                                                        & $35 / 80$ ($-4.9$)                                       \\
			$D_{\mathrm{Jaccard}}^{\mathrm{Pred}}$   & $-18.84 \pm 42.84$         & $-23.70$         & $25 / 80$                & $45 / 80$ ($+4.9$)                                         & ---                                                      \\
			\bottomrule
		\end{tabular}%
	}

\end{table}

Although unguided diversity is not globally positive on average, Table~\ref{tab:comparison_baselines} demonstrates that explanation-based metrics are substantially more reliable than conventional output baselines. Traditional diversity based on raw anomaly scores ($D_{\mathrm{Pearson}}^{\mathrm{Scores}}$) or binary predictions ($D_{\mathrm{Jaccard}}^{\mathrm{Pred}}$) fails on nearly three-quarters of the benchmark, collapsing to median correlations below $-23\%$. In contrast, all explanation-based metrics outperform $D_{\mathrm{Pearson}}^{\mathrm{Scores}}$ on roughly $60\%$ of the datasets ($46/80$ to $50/80$), with PD, $D_{\mathrm{MAE}}^{\mathrm{ALE}}$, and SHAP maintaining near-zero or positive medians (whereas $D_{\mathrm{Pearson}}^{\mathrm{ALE}}$ and LIME remain substantially less negative than the output baselines).

This advantage of explainability is particularly evident on clustered synthetic anomalies (\textit{Syn-Cluster} in Figure~\ref{fig:corr_perf_div}). On these datasets, output baselines drop below $-50\%$, indicating that maximizing score disagreement systematically hurts the ensemble. Conversely, global methods (PD and ALE) and SHAP maintain positive correlations. This illustrates the \textit{Rash\=omon Effect}: models can output similar anomaly scores while relying on different internal feature logic. Explanation-based diversity captures this functional logic, identifying complementary detectors where score-based metrics fail. Among explainers, LIME is somewhat penalized by random perturbation noise, whereas SHAP (especially rank-based NDCG) and global marginal curves (PD and ALE) provide more stable representations.

\subsection{The Minority-Error Trap in Unsupervised Score Diversity}
\label{sec:minority_trap}

To understand why raw correlations are negative on many datasets in Table~\ref{tab:comparison_baselines}, we examine how individual detector failures distort unsupervised diversity. Because there is only one true anomaly set in a dataset, there is essentially one way for detectors to be right, whereas there are countless ways to be wrong.

Consider the individual detector performance on dataset \textit{08} and on the \textit{Syn-Cluster} anomalies in Figure~\ref{fig:indivperf}. On \textit{08}, 13 out of 14 detectors achieve near-perfect detection, while a single detector (LOF) fails. Similarly, on \textit{Syn-Cluster}, global and subspace detectors accurately isolate the anomaly clusters, whereas local neighborhood detectors (LOF and KNN) fail because clustered anomalies form dense local structures. Because the accurate detectors all flag the same true anomalies, their output score vectors are strongly correlated and appear similar. Conversely, the failing detectors flag arbitrary normal points, making their output vectors appear diverse relative to the rest of the pool. We call this phenomenon the \textit{minority-error trap}: whenever most detectors succeed and a minority fail, output disagreement is driven by the errors of the failing minority.

To quantify this effect across all 80 datasets, we define the \textit{minority competence bias} of a diversity metric $D$ as the Pearson correlation across the $m=14$ detectors between individual performance $\mathrm{AUCPR}(M_i)$ and average pairwise diversity $\bar{D}(M_i) = \frac{1}{m-1}\sum_{j \neq i} D(M_i, M_j)$, denoted $\mathrm{Corr}(\mathrm{AUCPR}_m, \bar{D}(m))$. A strongly negative bias means that the most diverse models according to metric $D$ are the worst-performing detectors in the pool.

\begin{figure}[htb!]
	\centering
	\includegraphics[width=0.65\textwidth]{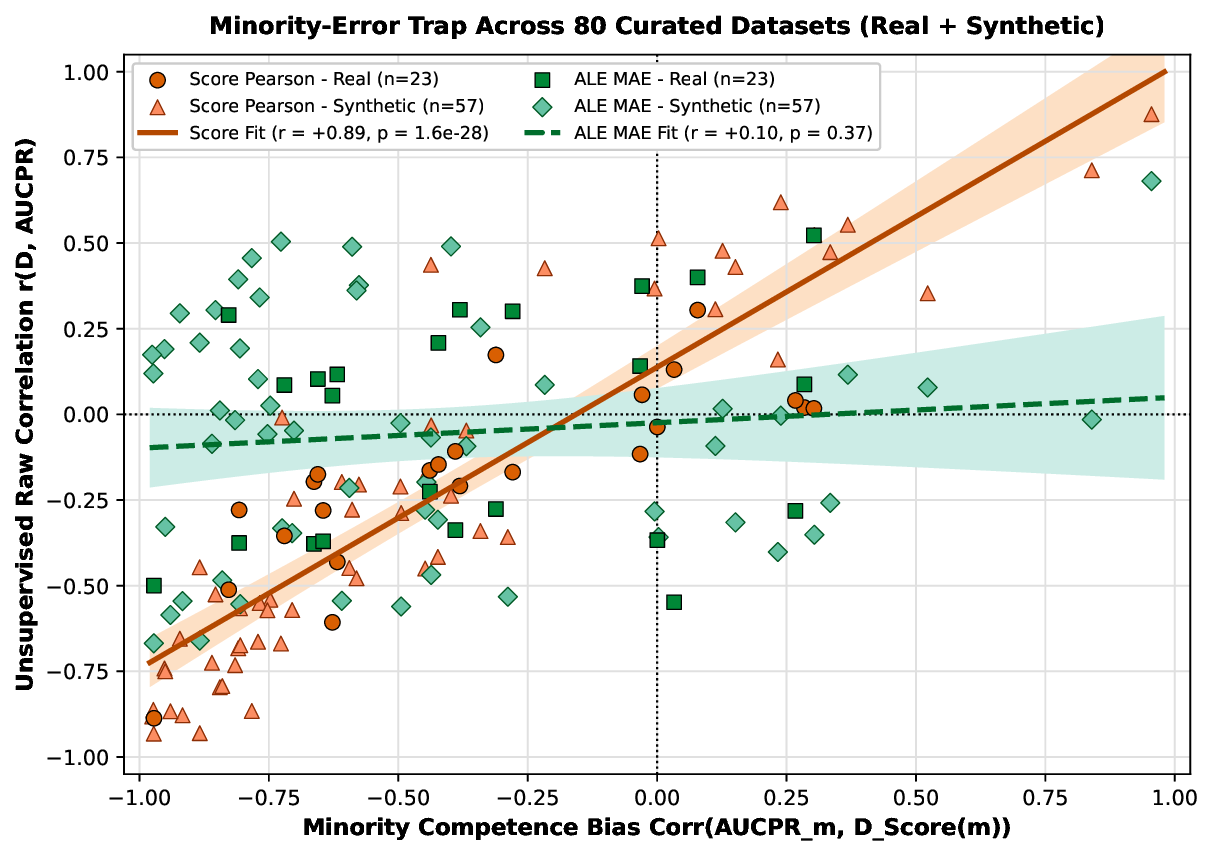}
	\caption{Empirical proof of the minority-error trap across the 80 selected ADBench datasets (23 real and 57 synthetic). Purely unsupervised raw correlation $r(D, \mathrm{AUCPR})$ as a function of the minority competence bias $\mathrm{Corr}(\mathrm{AUCPR}_m, \bar{D}(m))$: output score diversity ($D_{\mathrm{Pearson}}^{\mathrm{Scores}}$, orange) is tightly governed by the minority-error trap ($r = +0.89, p = 1.6 \times 10^{-28}$), whereas global ALE explainability ($D_{\mathrm{MAE}}^{\mathrm{ALE}}$, green) is unaffected ($r = +0.10, p = 0.37$).}
	\label{fig:proof_mechanism}
\end{figure}

Figure~\ref{fig:proof_mechanism} plots the raw correlation $r(D, \mathrm{AUCPR})$ against the minority competence bias across all 80 datasets. First, output score diversity ($D_{\mathrm{Pearson}}^{\mathrm{Scores}}$, orange) is governed directly by this trap ($r = +0.89$). Datasets where most models succeed except a few failing detectors (such as \textit{08}, \textit{22}, \textit{23}, and the \textit{Syn-Cluster} anomalies) fall into the bottom-left quadrant, where maximizing score diversity systematically selects the failing models. Second, global ALE explainability ($D_{\mathrm{MAE}}^{\mathrm{ALE}}$, green) is unaffected by this score bias ($r = +0.10$). Because ALE measures differences in standardized feature effects across the entire input space rather than only in the extreme anomaly tail, two accurate detectors can agree on which points are anomalous while still exhibiting strong explanation diversity.

Crucially, because raw correlations in this purely unsupervised setting are confounded by the presence of failing detectors, comparing the intrinsic complementarity of the different XAI methods requires controlling for individual model performance, which we investigate in Section~\ref{sec:divperftradeoff}.

\section{Controlling for Individual Model Performance}
\label{sec:divperftradeoff}

While computing diversity among anomaly detection algorithms provides valuable insights into their complementarity, relying on diversity alone can lead to a weak ensemble. If we strictly maximize diversity without considering the performance of the selected models, the ensemble may use weak algorithms simply because they exhibit highly distinct behaviors. In fact, an overly diverse algorithm can be one that has learned an incorrect representation of normality and therefore performs poorly. As we demonstrated in our previous work~\cite{levy2026analyzing}, individual model quality remains a critical prerequisite for effective ensembles. Across the majority of evaluated datasets, high individual performance showed a more prominent role than diversity in improving the overall performance of the ensemble. Consequently, a robust analysis must carefully take into account the interplay between individual performance and diversity.

In this section, we address our third research question (\textbf{RQ3}) by evaluating how diversity metrics behave once individual model performance is controlled via partial correlation, how feature dimensionality affects the complementarity of explanation-based versus output-based metrics, and how the methods compare in terms of computational cost.

\subsection{Partial Correlation Methodology}
\label{sec:methodotradeoff}

Building upon Equation~\ref{eq:loss} from~\cite{wood2023unified}, we formalize the expected performance of an ensemble, $\mathcal{P}_{\mathrm{ensemble}}$, as a linear combination of individual model performance and diversity. Let $\bar{\mathcal{P}}_{\mathrm{indiv}}$ denote the average individual performance of the selected base models, and $D$ represent their internal diversity. The ensemble performance can be approximated by the following trade-off:

\begin{equation}
	\label{eq:tradeoff}
	\mathcal{P}_{\mathrm{ensemble}} = \beta_{1} \bar{\mathcal{P}}_{\mathrm{indiv}} + \beta_{2} D
\end{equation}

where $\beta_{1}$ and $\beta_{2}$ are the respective weights assigned to individual performance and ensemble diversity. As established in prior work~\cite{levy2026analyzing}, the optimal calibration of these weights is highly dataset-dependent.

Equation~\ref{eq:tradeoff} shows that ensemble performance depends on both the individual performance of the models and their diversity. However, the raw correlation in Section~\ref{sec:divandperf} only looks at diversity without considering model performance. If an ensemble combines diverse models that happen to be poor detectors, its performance drops simply because the models are weak, not because diversity is bad.

To measure the effect of diversity independently of individual model quality, we use partial correlation. For each dataset, we compute the correlation between diversity $D$ and ensemble performance $\mathrm{AUCPR}$, controlling for the average performance of the models $\bar{\mathcal{P}}_{\mathrm{indiv}}$:
\begin{equation}
	\label{eq:partial_corr}
	r\big(D, \, \mathrm{AUCPR} \;\big|\; \bar{\mathcal{P}}_{\mathrm{indiv}}\big) = \frac{r_{D, \mathrm{AUCPR}} - r_{D, \bar{\mathcal{P}}} \, r_{\mathrm{AUCPR}, \bar{\mathcal{P}}}}{\sqrt{1 - r_{D, \bar{\mathcal{P}}}^2}\sqrt{1 - r_{\mathrm{AUCPR}, \bar{\mathcal{P}}}^2}}.
\end{equation}
This allows us to evaluate model complementarity at a fixed level of individual performance: when detectors have comparable quality, does choosing more diverse models actually improve the ensemble?

It is important to note that controlling for the mean individual performance $\bar{\mathcal{P}}_{\mathrm{indiv}}$ captures only the average quality of the selected detectors. Other factors, including the minimum performance within an ensemble, the variability in individual detector quality, and the composition of detector families, can also affect ensemble performance and are not explicitly modeled in this partial-correlation formulation.

\subsection{Partial Correlation Analysis}
\label{sec:partial_corr_analysis}

\begin{figure}[!htb]
	\centering
	\includegraphics[width=0.95\textwidth]{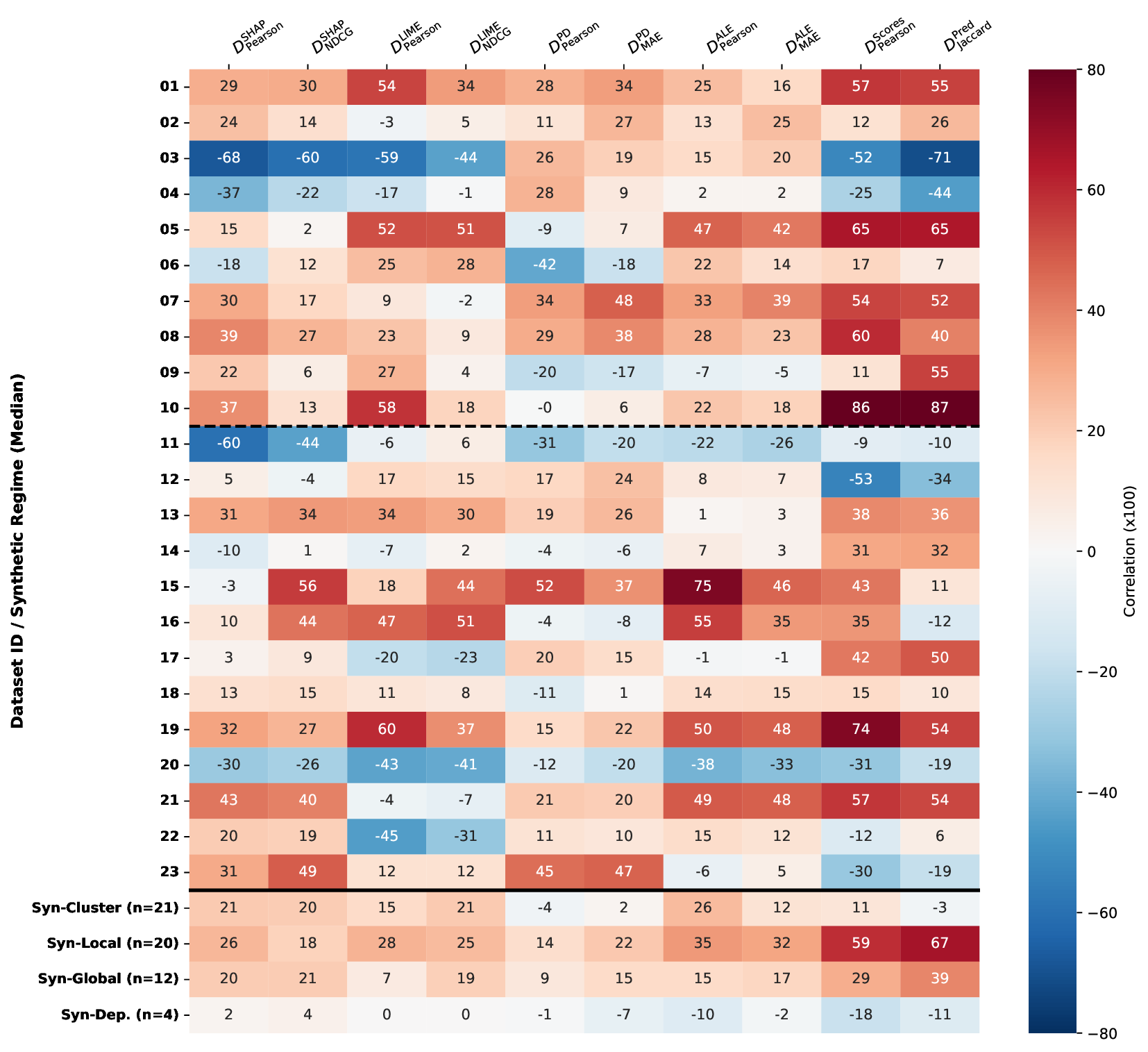}
	\caption{Performance-controlled partial correlation ($\times 10^2$) $r\big(D, \mathrm{AUCPR} \mid \bar{\mathcal{P}}_{\mathrm{indiv}}\big)$ between ensemble diversity and AUCPR controlling for mean individual model performance across the 23 real datasets (ordered by feature dimensionality $d$) and the median partial correlation across datasets for each of the four synthetic anomaly types (\textit{Syn-Cluster}, \textit{Syn-Local}, \textit{Syn-Global}, and \textit{Syn-Dep.}).}
	\label{fig:partial_corr_heatmap}
\end{figure}

\begin{figure}[!htb]
	\centering
	\includegraphics[width=0.95\textwidth]{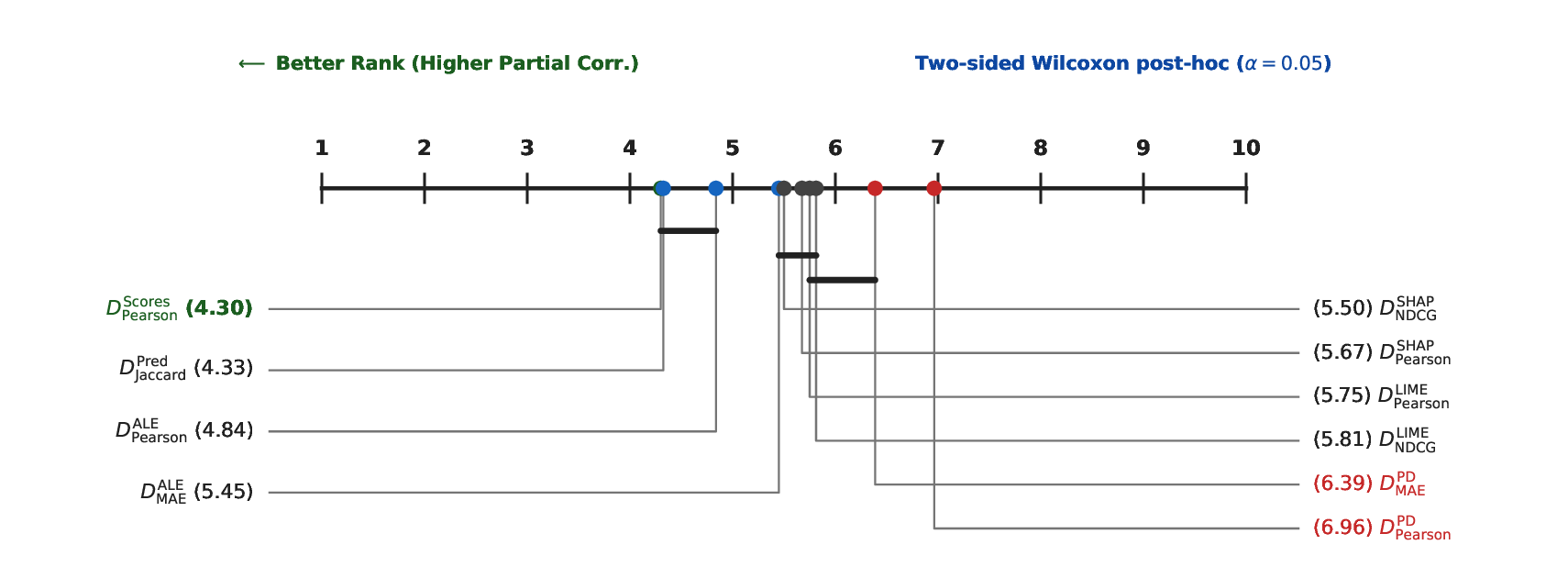}
	\caption{Critical Difference (CD) diagram of Dem\v{s}ar across all ten diversity metrics for performance-controlled partial correlation $r\big(D, \mathrm{AUCPR} \mid \bar{\mathcal{P}}_{\mathrm{indiv}}\big)$ on the 80 selected datasets ($n = 80$, Friedman $\chi^2 = 55.67, p = 9.06 \times 10^{-9}$). Horizontal thick bars connect cliques of statistically indistinguishable metrics according to the two-sided Wilcoxon signed-rank post-hoc test ($\alpha = 0.05$). Lower average rank indicates higher partial correlation with ensemble AUCPR.}
	\label{fig:cd_diagram_partial}
\end{figure}

We directly apply Equation~\ref{eq:partial_corr} across the 80 datasets to evaluate detector complementarity once the influence of weak detectors is removed. Figure~\ref{fig:partial_corr_heatmap} displays the partial correlation heatmap across all ten metrics for the 23 real datasets and the four synthetic anomaly types, Table~\ref{tab:partial_correlations} reports the global summary statistics and one-sided Wilcoxon signed-rank test $p$-values ($H_1$: median $> 0$)~\cite{demvsar2006statistical} across the full benchmark ($n=80$), and Figure~\ref{fig:cd_diagram_partial} presents the corresponding Critical Difference (CD) diagram of Dem\v{s}ar~\cite{demvsar2006statistical} with two-sided Wilcoxon post-hoc cliques ($\alpha = 0.05$).

\begin{table}[!htb]
	\centering
	\caption{Global partial correlations ($\times 10^2$) $r\big(D, \mathrm{AUCPR} \mid \bar{\mathcal{P}}_{\mathrm{indiv}}\big)$ across the 80 selected ADBench datasets (23 real and 57 synthetic), controlling for mean individual model performance. We report global mean $\pm$ standard deviation (reflecting variability across the $n = 80$ datasets after averaging similarity matrices and AUCPR over the 5 splits), global median, proportion of datasets with positive partial correlation ($>0$), and one-sided Wilcoxon signed-rank $p$-values ($H_1$: median $>0$). Statistically significant $p$-values ($p < 0.05$) and top values per column are highlighted in bold.}
	\label{tab:partial_correlations}

	\resizebox{0.8\textwidth}{!}{%
		\begin{tabular}{lcccc}
			\toprule
			\textbf{Diversity Metric}                & \textbf{Mean $\pm$ Std}     & \textbf{Median}   & \textbf{Positive ($>0$)} & \textbf{Wilcoxon $p$} \\
			\midrule
			\multicolumn{5}{l}{\textit{Local Explainability}}                                                                                             \\
			$D_{\mathrm{Pearson}}^{\mathrm{SHAP}}$   & $+14.82 \pm 26.02$          & $+19.60$          & $62/80$                  & $\mathbf{< 10^{-4}}$  \\
			$D_{\mathrm{NDCG}}^{\mathrm{SHAP}}$      & $+15.71 \pm 25.35$          & $+16.38$          & $61/80$                  & $\mathbf{< 10^{-4}}$  \\
			$D_{\mathrm{Pearson}}^{\mathrm{LIME}}$   & $+15.13 \pm 31.37$          & $+14.41$          & $56/80$                  & $\mathbf{< 10^{-4}}$  \\
			$D_{\mathrm{NDCG}}^{\mathrm{LIME}}$      & $+15.28 \pm 27.71$          & $+15.56$          & $60/80$                  & $\mathbf{< 10^{-4}}$  \\
			\midrule
			\multicolumn{5}{l}{\textit{Global Explainability}}                                                                                            \\
			$D_{\mathrm{Pearson}}^{\mathrm{PD}}$     & $+7.32 \pm 21.78$           & $+7.99$           & $50/80$                  & $\mathbf{0.0027}$     \\
			$D_{\mathrm{MAE}}^{\mathrm{PD}}$         & $+10.16 \pm 21.52$          & $+10.29$          & $55/80$                  & $\mathbf{< 10^{-4}}$  \\
			$D_{\mathrm{Pearson}}^{\mathrm{ALE}}$    & $+20.82 \pm 27.27$          & $+21.94$          & $64/80$                  & $\mathbf{< 10^{-4}}$  \\
			$D_{\mathrm{MAE}}^{\mathrm{ALE}}$        & $+18.31 \pm 23.13$          & $+17.89$          & $\mathbf{65/80}$         & $\mathbf{< 10^{-4}}$  \\
			\midrule
			\multicolumn{5}{l}{\textit{Baselines}}                                                                                                        \\
			$D_{\mathrm{Pearson}}^{\mathrm{Scores}}$ & $+23.94 \pm 41.29$          & $+25.51$          & $55/80$                  & $\mathbf{< 10^{-4}}$  \\
			$D_{\mathrm{Jaccard}}^{\mathrm{Pred}}$   & $\mathbf{+24.98 \pm 38.41}$ & $\mathbf{+30.86}$ & $56/80$                  & $\mathbf{< 10^{-4}}$  \\
			\bottomrule
		\end{tabular}%
	}

\end{table}

Comparing Figure~\ref{fig:partial_corr_heatmap}, Table~\ref{tab:partial_correlations}, and Figure~\ref{fig:cd_diagram_partial} with the raw correlations of Section~\ref{sec:divandperf} highlights three main results. First, once average individual detector performance $\bar{\mathcal{P}}_{\mathrm{indiv}}$ is controlled for, all ten diversity metrics achieve statistically significant positive correlations across the benchmark ($p \le 0.0027$). On dataset \textit{08} and across the \textit{Syn-Cluster}, \textit{Syn-Local}, and \textit{Syn-Global} anomaly types (Figure~\ref{fig:partial_corr_heatmap}), correlations that were strongly negative in Section~\ref{sec:divandperf} become clearly positive. This confirms Equations~\ref{eq:loss} and~\ref{eq:tradeoff}: when combining models of comparable individual quality, higher diversity consistently improves ensemble AUCPR.

Second, the CD diagram (Figure~\ref{fig:cd_diagram_partial}) reveals that $D_{\mathrm{Pearson}}^{\mathrm{Scores}}$ (average rank 4.30), $D_{\mathrm{Jaccard}}^{\mathrm{Pred}}$ (rank 4.33), and $D_{\mathrm{Pearson}}^{\mathrm{ALE}}$ (rank 4.84) form the top clique of statistically indistinguishable metrics ($p \ge 0.1225$ across all pairs within the clique), confirming that $D_{\mathrm{Pearson}}^{\mathrm{ALE}}$ is statistically equivalent in relative ranking to output baselines once individual performance is controlled. Mathematically, when detectors share a similar level of individual performance, differences in their output scores or predictions directly indicate that they detect different subsets of true anomalies, which explains their high peak medians ($+30.86\%$ and $+25.51\%$). However, output-based metrics exhibit much higher variability across datasets: their standard deviations ($\pm 38.41\%$ and $\pm 41.29\%$) are nearly twice that of $D_{\mathrm{MAE}}^{\mathrm{ALE}}$ ($\pm 23.13\%$), and they remain negative on roughly $30\%$ of the benchmark ($56/80$ and $55/80$ positive). This variability stems from the 1-dimensional nature of score outputs: even when controlling for individual performance, differences in raw anomaly scores can reflect ranking noise or arbitrary score variations on normal instances rather than genuine functional complementarity. In contrast, explanation-based diversity---led by global ALE ($D_{\mathrm{MAE}}^{\mathrm{ALE}}$ positive on $65/80 = 81.3\%$, $D_{\mathrm{Pearson}}^{\mathrm{ALE}}$ on $64/80 = 80.0\%$) and local SHAP ($D_{\mathrm{Pearson}}^{\mathrm{SHAP}}$ on $62/80 = 77.5\%$)---evaluates the underlying decision boundaries across all $d$ features, providing a far more stable and regular signal of detector complementarity across diverse data distributions.

Third, the CD diagram clearly separates ALE from PD among global methods: while ALE ranks in the top tier ($D_{\mathrm{Pearson}}^{\mathrm{ALE}}$ at rank 4.84 and $D_{\mathrm{MAE}}^{\mathrm{ALE}}$ at rank 5.45), PD metrics are relegated to the bottom of the benchmark ($D_{\mathrm{MAE}}^{\mathrm{PD}}$ at rank 6.39 and $D_{\mathrm{Pearson}}^{\mathrm{PD}}$ at rank 6.96, both significantly outperformed by ALE with $p \le 0.001$). Because PD averages predictions over marginal distributions, it extrapolates into unlikely regions when features are correlated, whereas ALE isolates conditional local effects. Among local methods, SHAP ($+19.60\%$ and $+16.38\%$ median, $62/80$ and $61/80$ positive) consistently achieves higher medians than LIME ($+14.41\%$ and $+15.56\%$ median), which is penalized by the variance of local random perturbations.

Finally, \ref{sec:app_aggregation} (Table~\ref{tab:agg_robustness}) confirms that our explainability findings persist under normalized score averaging (\textit{MinMax-Mean} and \textit{Z-Mean}): all XAI metrics remain significantly positive ($p \le 0.0041$), global ALE continues to outperform PD ($p \le 4.23 \times 10^{-4}$), and output diversity still suffers from the minority-error trap ($r \ge +0.852$).

Because the 57 synthetic datasets are generated from the 23 real base datasets (forming 23 parent blocks of 2 to 5 datasets), the primary Wilcoxon and Friedman tests above treat all $n = 80$ datasets as separate observations. To verify that our significance results do not rely on within-block dependence, \ref{sec:app_real_blocks} (Table~\ref{tab:partial_correlations_23}) repeats all tests using the $n = 23$ parent datasets as independent grouping units. When averaging each real dataset with its synthetic variants into 23 independent blocks, all ten metrics remain significantly positive ($p \le 0.0117$), the Friedman test remains significant ($\chi^2 = 32.45, p = 1.67 \times 10^{-4}$), and global ALE still significantly outperforms PD ($p \le 0.0027$) while tying the top output baselines ($p \ge 0.2861$). Even on the $n = 23$ real datasets alone, $8/10$ metrics remain significant ($p \le 0.0374$), led by global ALE ($p \le 0.0009$).

\subsection{Impact of Feature Dimensionality}
\label{sec:regime_shift}

To evaluate whether feature space dimensionality influences the effectiveness of diversity, Table~\ref{tab:partial_correlations_dim} compares partial correlations between the low-dimensional regime ($d \le 10, n = 35$) and the higher-dimensional regime ($d > 10, n = 45$, spanning up to $d = 166$).

\begin{table}[!htb]
	\centering
	\caption{Comparison of partial correlations ($\times 10^2$) $r\big(D, \mathrm{AUCPR} \mid \bar{\mathcal{P}}_{\mathrm{indiv}}\big)$ between the low-dimensional regime ($d \le 10, n = 35$) and the higher-dimensional regime ($d > 10, n = 45$). We report median partial correlation, proportion of positive datasets ($>0$), and one-sided Wilcoxon signed-rank $p$-values ($H_1$: median $>0$), computed across datasets after averaging similarity matrices and AUCPR over the 5 splits.}
	\label{tab:partial_correlations_dim}

	\resizebox{0.88\textwidth}{!}{%
		\begin{tabular}{lcccccc}
			\toprule
			                                         & \multicolumn{3}{c}{\textbf{Low-Dim Regime ($d \le 10, n = 35$)}} & \multicolumn{3}{c}{\textbf{High-Dim Regime ($d > 10, n = 45$)}}                                                                                                \\
			\cmidrule(lr){2-4} \cmidrule(lr){5-7}
			\textbf{Diversity Metric}                & \textbf{Median}                                                  & \textbf{Positive ($>0$)}                                        & \textbf{Wilcoxon $p$} & \textbf{Median}   & \textbf{Positive ($>0$)} & \textbf{Wilcoxon $p$} \\
			\midrule
			\multicolumn{7}{l}{\textit{Local Explainability}}                                                                                                                                                                                                                            \\
			$D_{\mathrm{Pearson}}^{\mathrm{SHAP}}$   & $+21.56$                                                         & $26/35$                                                         & $\mathbf{0.0011}$     & $+13.65$          & $\mathbf{36/45}$         & $\mathbf{< 10^{-4}}$  \\
			$D_{\mathrm{NDCG}}^{\mathrm{SHAP}}$      & $+13.57$                                                         & $27/35$                                                         & $\mathbf{0.0003}$     & $+17.69$          & $34/45$                  & $\mathbf{0.0001}$     \\
			$D_{\mathrm{Pearson}}^{\mathrm{LIME}}$   & $+15.28$                                                         & $23/35$                                                         & $\mathbf{0.0065}$     & $+12.35$          & $33/45$                  & $\mathbf{0.0005}$     \\
			$D_{\mathrm{NDCG}}^{\mathrm{LIME}}$      & $+15.17$                                                         & $27/35$                                                         & $\mathbf{0.0007}$     & $+15.95$          & $33/45$                  & $\mathbf{0.0004}$     \\
			\midrule
			\multicolumn{7}{l}{\textit{Global Explainability}}                                                                                                                                                                                                                           \\
			$D_{\mathrm{Pearson}}^{\mathrm{PD}}$     & $+10.78$                                                         & $22/35$                                                         & $\mathbf{0.0325}$     & $+5.37$           & $28/45$                  & $\mathbf{0.0160}$     \\
			$D_{\mathrm{MAE}}^{\mathrm{PD}}$         & $+15.10$                                                         & $26/35$                                                         & $\mathbf{0.0032}$     & $+9.18$           & $29/45$                  & $\mathbf{0.0047}$     \\
			$D_{\mathrm{Pearson}}^{\mathrm{ALE}}$    & $+21.97$                                                         & $28/35$                                                         & $\mathbf{< 10^{-4}}$  & $+18.64$          & $\mathbf{36/45}$         & $\mathbf{< 10^{-4}}$  \\
			$D_{\mathrm{MAE}}^{\mathrm{ALE}}$        & $+21.07$                                                         & $\mathbf{29/35}$                                                & $\mathbf{< 10^{-4}}$  & $+11.50$          & $\mathbf{36/45}$         & $\mathbf{< 10^{-4}}$  \\
			\midrule
			\multicolumn{7}{l}{\textit{Baselines}}                                                                                                                                                                                                                                       \\
			$D_{\mathrm{Pearson}}^{\mathrm{Scores}}$ & $+20.91$                                                         & $26/35$                                                         & $\mathbf{0.0023}$     & $\mathbf{+30.65}$ & $29/45$                  & $\mathbf{0.0003}$     \\
			$D_{\mathrm{Jaccard}}^{\mathrm{Pred}}$   & $\mathbf{+40.32}$                                                & $26/35$                                                         & $\mathbf{0.0003}$     & $+20.24$          & $30/45$                  & $\mathbf{0.0002}$     \\
			\bottomrule
		\end{tabular}%
	}

\end{table}

The most important takeaway from Table~\ref{tab:partial_correlations_dim} is that the benefit of diversity once individual performance is controlled holds across both dimensional regimes: every single metric achieves statistically significant positive correlations in both low- and high-dimensional spaces ($p \le 0.0325$). In particular, global ALE metrics maintain remarkable consistency, being positive on roughly $80\%$ of datasets in both regimes ($29/35 = 82.9\%$ and $28/35 = 80.0\%$ for $d \le 10$, and $36/45 = 80.0\%$ for both ALE metrics when $d > 10$).

While diversity remains consistently beneficial overall, feature dimensionality introduces a practical nuance between uniform and rank-based explanation metrics. When dimensionality increases ($d > 10$), less informative features become more frequent. As a result, metrics that average explanations uniformly across all $d$ features experience a slight dilution in median correlation: $D_{\mathrm{MAE}}^{\mathrm{ALE}}$ decreases from $+21.07\%$ to $+11.50\%$, and $D_{\mathrm{Pearson}}^{\mathrm{SHAP}}$ from $+21.56\%$ to $+13.65\%$. Conversely, rank-discounted metrics such as $D_{\mathrm{NDCG}}^{\mathrm{SHAP}}$ ($+13.57\%$ to $+17.69\%$) and $D_{\mathrm{NDCG}}^{\mathrm{LIME}}$ ($+15.17\%$ to $+15.95\%$), as well as $D_{\mathrm{Pearson}}^{\mathrm{ALE}}$ ($+18.64\%$), remain steady because they focus on top-ranked features rather than averaging over noisy dimensions. In practice, explanation-based diversity can be reliably applied across any dimensionality, with rank-discounted metrics offering an added layer of stability in higher-dimensional spaces.

\subsection{Computational Cost}
\label{sec:computational_cost}

An important issue that we did not address in our previous work~\cite{levy2026analyzing} is the computational cost, which can be a critical practical consideration for real-world scenarios. It is well known that calculating local attributions like SHAP over entire datasets can be prohibitively expensive~\cite{molnar2020interpretable}. In this subsection, we quantify the computational cost of our proposed approach across the evaluated methods.

\begin{figure}[htb!]
	\centering
	\begin{subfigure}[b]{\textwidth}
		\centering
		\includegraphics[width=0.98\textwidth]{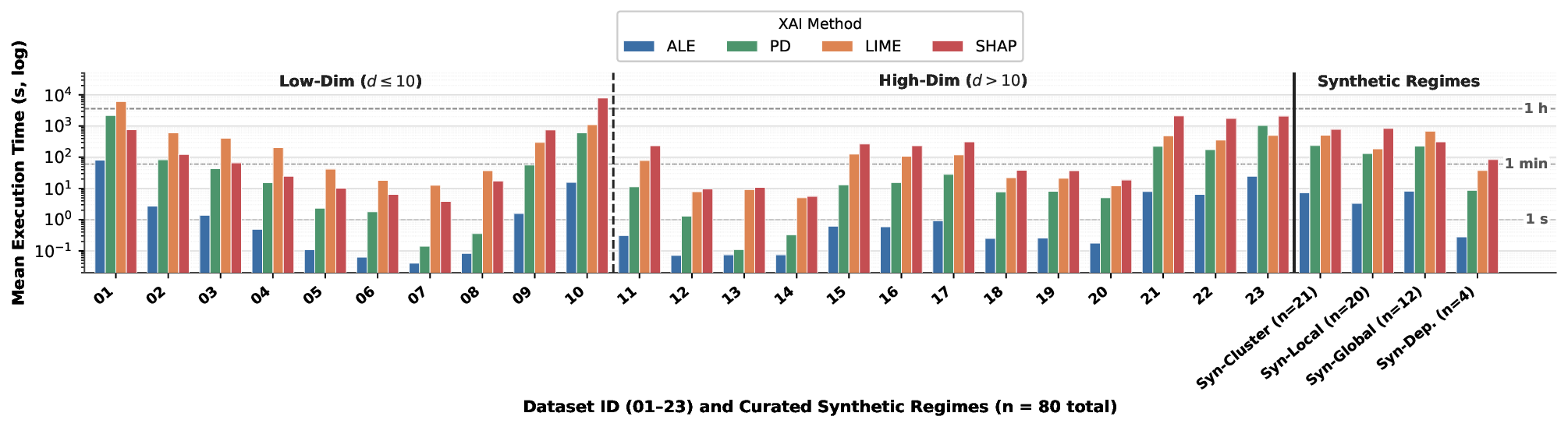}
		\caption{Mean execution time grouped by real dataset ID (\textit{01}--\textit{23}) and synthetic regime ($n=80$ datasets).}
		\label{fig:time_dataset}
	\end{subfigure}
	\vspace{0.35cm}
	\begin{subfigure}[b]{\textwidth}
		\centering
		\includegraphics[width=0.98\textwidth]{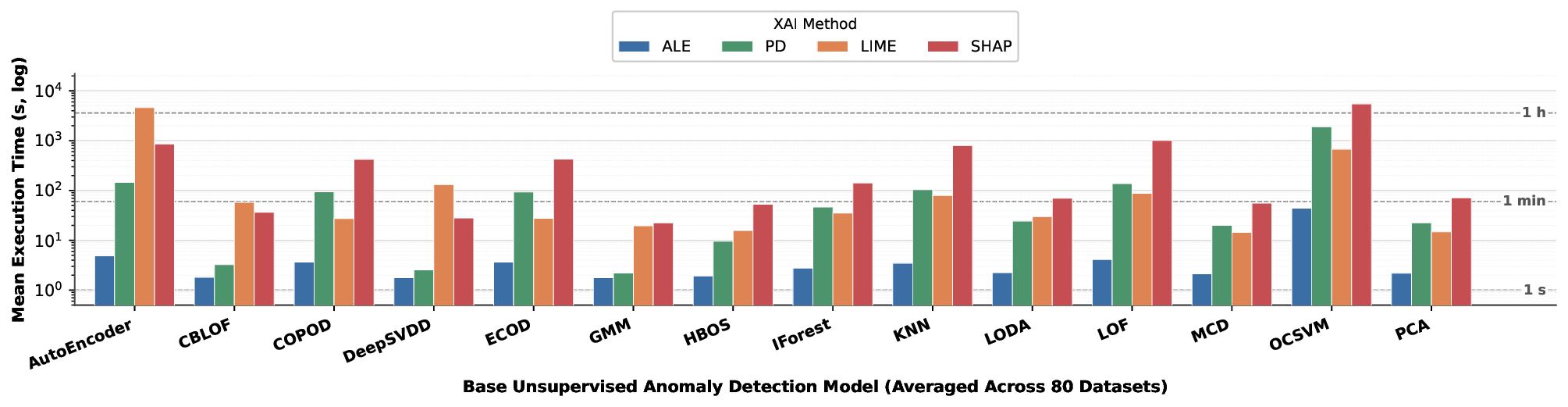}
		\caption{Mean execution time grouped by base anomaly detection model across all 80 datasets.}
		\label{fig:time_model}
	\end{subfigure}
	\caption{Computational efficiency analysis on a logarithmic time scale (seconds): Mean execution times of the four XAI methods evaluated across (a) the 80 selected ADBench datasets and (b) the 14 base UAD models. Horizontal dashed guides indicate $1\text{ s}$, $1\text{ min}$, and $1\text{ h}$.}
	\label{fig:time_analysis}
\end{figure}

As illustrated on a logarithmic scale in Figure~\ref{fig:time_analysis}, the four explainability techniques exhibit large differences in computational cost across the 80 datasets and 14 base models. Across the full benchmark, KernelSHAP is the most expensive method ($677.4\text{ s}$ mean, $21.8\text{ s}$ median), followed by LIME ($417.0\text{ s}$ mean, $6.4\text{ s}$ median) and PD ($186.1\text{ s}$ mean, $2.6\text{ s}$ median), whereas global ALE achieves high efficiency ($5.76\text{ s}$ mean, $0.28\text{ s}$ median)---running roughly $32\times$ faster than PD, $72\times$ faster than LIME, and $118\times$ faster than KernelSHAP on average. Notably, unlike ALE, PD is not uniformly lightweight: because PD marginalizes across all $N$ training samples at every grid point ($\mathcal{O}(N \cdot g \cdot d)$ evaluations), its runtime increases sharply on large or high-dimensional datasets (\textit{e.g.}, $2{,}178\text{ s}$ on dataset \textit{01} and $1{,}046\text{ s}$ on \textit{23}). In contrast, ALE accumulates localized differences within populated quantile intervals ($\mathcal{O}(N \cdot d)$ evaluations), keeping runtimes near or below one second across almost all small- and medium-sized datasets and under $25\text{ s}$ even at $d = 166$ (dataset \textit{23}). Across datasets (Figure~\ref{fig:time_dataset}), execution times span nearly five orders of magnitude, scaling sharply with sample size $N$ (such as \textit{01} with $N=95{,}156$ and \textit{10} with $N=19{,}020$) and feature dimensionality $d$ (such as \textit{21}, \textit{22}, and \textit{23}).

Furthermore, the underlying detector architecture strongly governs explanation latency (Figure~\ref{fig:time_model}). Kernel-based OCSVM incurs the highest overhead for KernelSHAP ($5{,}498\text{ s}$ mean), PD ($1{,}900\text{ s}$), and ALE ($44.2\text{ s}$) due to repeated kernel evaluations over support vectors. Autoencoder dominates LIME execution time ($4{,}621\text{ s}$ mean) and ranks second under SHAP ($849\text{ s}$) because LIME's instance-wise random perturbation loop triggers repeated neural forward passes. Nearest-neighbor detectors such as LOF ($1{,}011\text{ s}$ SHAP, $137\text{ s}$ PD) and KNN ($800\text{ s}$ SHAP, $104\text{ s}$ PD) also suffer from distance-query overhead, whereas parametric, projection, and histogram models (\textit{e.g.}, GMM, MCD, PCA, HBOS, CBLOF) remain orders of magnitude faster (executing in under $2.2\text{ s}$ on average with ALE).

Juxtaposing these profiles with our correlation results reveals a distinct performance-efficiency trade-off. While local SHAP metrics yield strong correlations for assessing diversity (especially $D_{\mathrm{NDCG}}^{\mathrm{SHAP}}$ in higher dimensions), they are the most computationally demanding ($118\times$ slower than ALE). Conversely, global ALE ($D_{\mathrm{Pearson}}^{\mathrm{ALE}}$ and $D_{\mathrm{MAE}}^{\mathrm{ALE}}$) achieves the highest consistency across the 80 datasets ($80.0\%\text{--}81.3\%$ positive) while maintaining sub-second median execution time. For smaller datasets or scenarios where offline training time is not a constraining factor, SHAP remains a strong choice for capturing model complementarity. However, for large-scale datasets or resource-constrained environments, ALE emerges as a highly scalable alternative, offering an excellent compromise between computational efficiency and reliably measuring complementarity.
This finding aligns with recent literature emphasizing the need to balance explanation fidelity with computational tractability when deploying XAI in production systems~\cite{gade2019explainable,slack2021reliable}.

\section{Conclusion and Future Work}
\label{sec:conclusion}

In this paper, we explored the use of explainability metrics to assess diversity in ensembles in the specific case of UAD. Specifically, we used SHAP, LIME, PD, and ALE to construct dissimilarity matrices and compute the diversity metric among UAD models. Evaluated across 80 benchmark datasets (23 real-world datasets and 57 synthetic variants) and 14 diverse detectors, our study points to three main conclusions within this benchmark and experimental setup. First, without controlling for model performance, selecting similar models is often safer than maximizing diversity. Because there is essentially one way to be right and many ways to be wrong, good detectors tend to agree while failing detectors diverge (the \textit{minority-error trap}), causing output baselines to fail severely while explainability metrics remain far more resilient. Second, once individual model performance is controlled via partial correlation, higher model diversity consistently improves ensemble performance across all metrics. While output baselines achieve high peak medians once individual performance is controlled because accurate detectors with different outputs catch different true anomalies, they remain highly unstable across datasets (failing on roughly $30\%$ of the benchmark), whereas XAI metrics led by global ALE ($D_{\mathrm{MAE}}^{\mathrm{ALE}}$ and $D_{\mathrm{Pearson}}^{\mathrm{ALE}}$) and local SHAP are far more regular, achieving positive complementarity on over $80\%$ of datasets with nearly half the standard deviation. Third, comparing explainability methods shows that ALE strongly outperforms PD and SHAP outperforms LIME, while in higher dimensions ($d > 10$), uniform averaging across all $d$ features experiences partial dilution, making rank-discounted metrics such as $D_{\mathrm{NDCG}}^{\mathrm{SHAP}}$ and correlation-based $D_{\mathrm{Pearson}}^{\mathrm{ALE}}$ particularly effective.

It is important to note that these advantages of explanation-based diversity are established within our selected benchmark of 80 curated datasets, our pool of 14 PyOD detectors with default hyperparameters, and our experimental settings (ensembles of size $k=3$, five 80\%/20\% splits, and AUCPR evaluation). Behavior may differ on other data domains, larger ensembles, tuned detectors, or alternative evaluation metrics, and generalizing these findings beyond this setup remains to be verified.

\subsection{Limitations}
A key conceptual limitation of our framework lies in the nature of post-hoc explainers. Feature attributions generated by KernelSHAP, LIME, ALE, and PD are surrogate approximations rather than exact analytical representations of the underlying models' decision surfaces. Consequently, explanation-based diversity serves as an operational proxy for model behavioral disagreement rather than an exact measure of functional diversity. These explainers carry well-documented approximation characteristics: KernelSHAP relies on background data summarization ($k=50$ centroids here), LIME exhibits perturbation sampling variance across random seeds, and PD is prone to extrapolation under collinearity (which ALE partially mitigates)~\cite{molnar2020interpretable}. Nevertheless, even with this approximation noise, explanation-based diversity outperforms standard output-based metrics in our experiments, capturing behavioral differences between detectors that simple anomaly scores hide. Furthermore, while our benchmark focuses on inter-family diversity across fundamentally distinct inductive biases, assessing fine-grained intra-family diversity (\textit{e.g.}, varying neighborhood sizes in KNN/LOF or tree depths in IForest) remains an orthogonal problem. Finally, our partial-correlation analysis controls only for the mean individual performance of each ensemble; minimum detector performance, variability in individual detector quality, and detector-family composition may also influence ensemble performance.

\subsection{Future Work}
Building on these findings, a direct next step is to combine reliable XAI diversity metrics, such as global ALE or rank-based SHAP, with an unsupervised performance estimator (for example, consensus-based pseudo-ground-truth scoring) to filter out weak models before building an ensemble. Predicting exactly when to prioritize diversity over individual accuracy also remains an open challenge. Currently, there is a lack of a systematic method for determining the optimal balance between these two key factors. A critical avenue for future research is the development of meta-learning approaches capable of dynamically determining the weight of diversity based on intrinsic dataset characteristics, such as dimensionality or feature correlation. In particular, to overcome the dilution observed for uniformly averaged metrics (most notably $D_{\mathrm{MAE}}^{\mathrm{ALE}}$ and $D_{\mathrm{Pearson}}^{\mathrm{SHAP}}$) when $d > 10$, a promising extension consists of weighting feature-wise differences by unsupervised feature importance or top-feature rankings rather than averaging uniformly across all $d$ features.

Beyond ensemble construction, a major challenge in real-world UAD is model evaluation without ground-truth labels. Traditional pseudo-labeling or consensus methods suffer from a "lazy consensus" bias, rewarding models that find obvious anomalies while penalizing specialized detectors. Future frameworks could leverage explainability as a diagnostic evaluation tool. By examining local and global explanations, we could validate a model's logical divergence, distinguishing poor models trapped in the minority-error regime from highly specialized ones that successfully discover complex, unique outliers.

Another promising avenue for future investigation is the exploration of intra-family diversity as done in~\cite{schubert2012evaluation} using output-based diversity. While this study deliberately focuses on inter-family ensembling to maximize complementarity across distinct algorithmic paradigms, diversity can also emerge from hyperparameter variations within the same algorithm class. For instance, altering the neighborhood size $k$ in KNN and LOF, adjusting kernel bandwidths in OCSVM, or varying compression bottlenecks in autoencoders can lead to different decision boundaries. Systematically investigating whether explanation-based diversity can capture these subtle intra-family variations constitutes a valuable extension of our framework.

Furthermore, while this study focuses on tabular anomaly detectors for empirical evaluation, the core paradigm of explanation-based diversity is entirely model- and modality-agnostic. A natural extension of this work is its application to modern representation learning and foundation models. For instance, in image anomaly detection, our diversity matrices could be adapted to leverage saliency maps like Grad-CAM~\cite{selvaraju2017grad}, or attention weights in Transformer-based architectures.

Finally, extending this explanation-based diversity framework to time series data presents a more complex challenge. Quantifying model diversity in this domain requires perturbation-based explainability methods to explicitly account for temporal dependencies. However, adapting these techniques to the sequential and high-dimensional nature of time series inevitably increases the computational cost. Although specialized approximations have been developed for time series~\cite{nayebi2023windowshap}, they remain computationally prohibitive when applied to large-scale, real-world datasets.

\vspace{0.5cm}
\noindent \textbf{Acknowledgments:}
The research presented in this paper has received funding from the National Association for Research and Technology under grant number CIFRE 2023/1398 and from Soben company. The authors also thank the National Agency for Research for funding the project MIMICO under grant number ANR-24-CE23-0380.


\bibliographystyle{elsarticle-num}
\bibliography{main}

\appendix

\section{Model Performance}
\label{sec:appindivperf}

\begin{table}[H]
	\centering
	\caption{AUCPR of each model across 5 splits for all 23 real ADBench datasets and the average AUCPR across datasets for each of the four synthetic anomaly types (totaling $n = 80$ datasets). The best performance for each dataset or synthetic group is highlighted in bold.}
	\label{tab:indivperf}

	\scriptsize
	\renewcommand{\arraystretch}{0.86}

	\resizebox{0.92\textwidth}{!}{%
		\begin{tabular}{l ccccccc}
			\toprule
			\textbf{Dataset}     & \textbf{CBLOF}           & \textbf{Autoencoder} & \textbf{GMM}             & \textbf{PCA}             & \textbf{MCD}             & \textbf{OCSVM}           & \textbf{LOF}             \\
			\midrule
			01                   & $0.54 \pm 0.26$          & $0.30 \pm 0.26$      & $0.44 \pm 0.20$          & $0.54 \pm 0.25$          & $0.01 \pm 0.00$          & $0.59 \pm 0.23$          & $0.02 \pm 0.01$          \\
			02                   & $0.16 \pm 0.05$          & $0.14 \pm 0.04$      & $0.20 \pm 0.04$          & $0.23 \pm 0.04$          & $0.08 \pm 0.02$          & $0.21 \pm 0.04$          & $0.10 \pm 0.02$          \\
			03                   & $0.18 \pm 0.03$          & $0.22 \pm 0.03$      & $0.16 \pm 0.02$          & $0.21 \pm 0.03$          & $\mathbf{0.51 \pm 0.02}$ & $0.20 \pm 0.03$          & $0.19 \pm 0.02$          \\
			04                   & $0.33 \pm 0.12$          & $0.39 \pm 0.16$      & $0.33 \pm 0.09$          & $0.43 \pm 0.09$          & $\mathbf{0.72 \pm 0.10}$ & $0.41 \pm 0.10$          & $0.12 \pm 0.03$          \\
			05                   & $0.49 \pm 0.04$          & $0.52 \pm 0.04$      & $0.51 \pm 0.03$          & $0.50 \pm 0.04$          & $0.50 \pm 0.03$          & $0.48 \pm 0.04$          & $0.43 \pm 0.04$          \\
			06                   & $0.29 \pm 0.07$          & $0.50 \pm 0.17$      & $0.41 \pm 0.12$          & $0.52 \pm 0.14$          & $0.39 \pm 0.11$          & $0.45 \pm 0.15$          & $0.28 \pm 0.09$          \\
			07                   & $0.64 \pm 0.16$          & $0.61 \pm 0.25$      & $0.69 \pm 0.20$          & $0.87 \pm 0.12$          & $0.92 \pm 0.13$          & $0.89 \pm 0.09$          & $0.29 \pm 0.06$          \\
			08                   & $0.88 \pm 0.06$          & $0.89 \pm 0.06$      & $0.92 \pm 0.04$          & $0.96 \pm 0.02$          & $0.97 \pm 0.02$          & $0.93 \pm 0.04$          & $0.33 \pm 0.04$          \\
			09                   & $0.56 \pm 0.06$          & $0.50 \pm 0.04$      & $0.56 \pm 0.06$          & $0.52 \pm 0.05$          & $\mathbf{0.62 \pm 0.04}$ & $0.54 \pm 0.06$          & $0.36 \pm 0.03$          \\
			10                   & $0.65 \pm 0.01$          & $0.63 \pm 0.02$      & $0.66 \pm 0.01$          & $0.59 \pm 0.01$          & $0.63 \pm 0.01$          & $0.62 \pm 0.01$          & $0.54 \pm 0.01$          \\
			\midrule
			11                   & $0.24 \pm 0.06$          & $0.43 \pm 0.07$      & $0.46 \pm 0.08$          & $0.12 \pm 0.04$          & $0.08 \pm 0.03$          & $0.32 \pm 0.07$          & $0.45 \pm 0.16$          \\
			12                   & $0.15 \pm 0.07$          & $0.23 \pm 0.13$      & $0.17 \pm 0.07$          & $0.34 \pm 0.18$          & $\mathbf{0.70 \pm 0.24}$ & $0.22 \pm 0.11$          & $0.47 \pm 0.19$          \\
			13                   & $0.97 \pm 0.07$          & $0.97 \pm 0.07$      & $0.78 \pm 0.27$          & $0.97 \pm 0.07$          & $0.72 \pm 0.23$          & $0.92 \pm 0.17$          & $0.97 \pm 0.07$          \\
			14                   & $0.57 \pm 0.26$          & $0.55 \pm 0.16$      & $0.52 \pm 0.23$          & $\mathbf{0.60 \pm 0.27}$ & $0.55 \pm 0.23$          & $0.57 \pm 0.21$          & $0.52 \pm 0.18$          \\
			15                   & $0.36 \pm 0.04$          & $0.33 \pm 0.03$      & $0.35 \pm 0.02$          & $0.32 \pm 0.13$          & $0.31 \pm 0.02$          & $0.42 \pm 0.03$          & $0.27 \pm 0.04$          \\
			16                   & $0.44 \pm 0.09$          & $0.37 \pm 0.01$      & $0.49 \pm 0.04$          & $0.54 \pm 0.23$          & $0.40 \pm 0.05$          & $0.57 \pm 0.07$          & $0.18 \pm 0.03$          \\
			17                   & $0.47 \pm 0.04$          & $0.53 \pm 0.02$      & $0.47 \pm 0.03$          & $0.36 \pm 0.02$          & $0.35 \pm 0.03$          & $0.41 \pm 0.02$          & $0.41 \pm 0.03$          \\
			18                   & $0.49 \pm 0.31$          & $0.54 \pm 0.28$      & $0.42 \pm 0.17$          & $0.77 \pm 0.19$          & $0.66 \pm 0.14$          & $0.75 \pm 0.17$          & $0.73 \pm 0.16$          \\
			19                   & $0.91 \pm 0.03$          & $0.89 \pm 0.03$      & $0.94 \pm 0.02$          & $0.75 \pm 0.08$          & $\mathbf{0.96 \pm 0.02}$ & $0.86 \pm 0.05$          & $0.83 \pm 0.05$          \\
			20                   & $0.34 \pm 0.08$          & $0.32 \pm 0.06$      & $\mathbf{0.36 \pm 0.08}$ & $0.32 \pm 0.06$          & $\mathbf{0.36 \pm 0.07}$ & $0.33 \pm 0.07$          & $0.34 \pm 0.09$          \\
			21                   & $0.67 \pm 0.07$          & $0.56 \pm 0.03$      & $0.53 \pm 0.01$          & $0.60 \pm 0.02$          & $\mathbf{0.77 \pm 0.01}$ & $0.65 \pm 0.01$          & $0.41 \pm 0.02$          \\
			22                   & $\mathbf{1.00 \pm 0.00}$ & $0.26 \pm 0.17$      & $0.35 \pm 0.10$          & $0.95 \pm 0.04$          & $0.68 \pm 0.09$          & $0.99 \pm 0.01$          & $0.03 \pm 0.02$          \\
			23                   & $\mathbf{1.00 \pm 0.00}$ & $0.33 \pm 0.08$      & $0.91 \pm 0.04$          & $\mathbf{1.00 \pm 0.00}$ & $\mathbf{1.00 \pm 0.00}$ & $\mathbf{1.00 \pm 0.00}$ & $0.17 \pm 0.09$          \\
			\midrule
			Syn-Cluster ($n=21$) & $0.65 \pm 0.19$          & $0.79 \pm 0.18$      & $0.56 \pm 0.19$          & $0.95 \pm 0.08$          & $0.72 \pm 0.27$          & $0.85 \pm 0.13$          & $0.35 \pm 0.29$          \\
			Syn-Local ($n=20$)   & $0.68 \pm 0.24$          & $0.71 \pm 0.24$      & $0.75 \pm 0.24$          & $0.63 \pm 0.24$          & $0.50 \pm 0.29$          & $0.71 \pm 0.24$          & $\mathbf{0.76 \pm 0.23}$ \\
			Syn-Global ($n=12$)  & $0.91 \pm 0.13$          & $0.91 \pm 0.10$      & $0.94 \pm 0.11$          & $0.86 \pm 0.14$          & $0.79 \pm 0.26$          & $0.94 \pm 0.07$          & $0.67 \pm 0.28$          \\
			Syn-Dep.\ ($n=4$)    & $0.30 \pm 0.06$          & $0.28 \pm 0.04$      & $0.37 \pm 0.07$          & $0.29 \pm 0.05$          & $\mathbf{0.47 \pm 0.13}$ & $0.29 \pm 0.05$          & $0.30 \pm 0.06$          \\
			\bottomrule
		\end{tabular}
	}
	\vspace{0.15cm}

	\resizebox{0.92\textwidth}{!}{%
		\begin{tabular}{l ccccccc}
			\toprule
			\textbf{Dataset}     & \textbf{DeepSVDD} & \textbf{IForest}         & \textbf{KNN}             & \textbf{LODA}   & \textbf{ECOD}            & \textbf{HBOS}            & \textbf{COPOD}           \\
			\midrule
			01                   & $0.37 \pm 0.19$   & $0.01 \pm 0.00$          & $0.42 \pm 0.25$          & $0.25 \pm 0.19$ & $\mathbf{0.60 \pm 0.15}$ & $0.01 \pm 0.00$          & $0.01 \pm 0.00$          \\
			02                   & $0.21 \pm 0.04$   & $0.20 \pm 0.04$          & $0.18 \pm 0.05$          & $0.22 \pm 0.10$ & $\mathbf{0.46 \pm 0.06}$ & $0.15 \pm 0.05$          & $0.45 \pm 0.06$          \\
			03                   & $0.23 \pm 0.03$   & $0.30 \pm 0.04$          & $0.24 \pm 0.02$          & $0.11 \pm 0.04$ & $0.29 \pm 0.04$          & $0.25 \pm 0.02$          & $0.18 \pm 0.01$          \\
			04                   & $0.40 \pm 0.17$   & $0.57 \pm 0.14$          & $0.38 \pm 0.11$          & $0.25 \pm 0.09$ & $0.55 \pm 0.11$          & $0.56 \pm 0.10$          & $0.24 \pm 0.07$          \\
			05                   & $0.47 \pm 0.08$   & $0.50 \pm 0.05$          & $0.52 \pm 0.04$          & $0.42 \pm 0.06$ & $0.48 \pm 0.04$          & $\mathbf{0.55 \pm 0.06}$ & $0.52 \pm 0.05$          \\
			06                   & $0.45 \pm 0.16$   & $0.50 \pm 0.15$          & $0.44 \pm 0.15$          & $0.51 \pm 0.17$ & $0.51 \pm 0.18$          & $0.50 \pm 0.08$          & $\mathbf{0.65 \pm 0.18}$ \\
			07                   & $0.93 \pm 0.09$   & $\mathbf{0.97 \pm 0.05}$ & $0.80 \pm 0.17$          & $0.86 \pm 0.20$ & $0.95 \pm 0.10$          & $0.84 \pm 0.20$          & $0.95 \pm 0.10$          \\
			08                   & $0.86 \pm 0.14$   & $0.97 \pm 0.02$          & $0.92 \pm 0.04$          & $0.98 \pm 0.01$ & $\mathbf{0.99 \pm 0.01}$ & $0.96 \pm 0.02$          & $\mathbf{0.99 \pm 0.01}$ \\
			09                   & $0.53 \pm 0.08$   & $0.47 \pm 0.04$          & $0.54 \pm 0.07$          & $0.44 \pm 0.11$ & $0.53 \pm 0.06$          & $0.32 \pm 0.04$          & $0.38 \pm 0.04$          \\
			10                   & $0.57 \pm 0.01$   & $0.63 \pm 0.01$          & $\mathbf{0.74 \pm 0.01}$ & $0.56 \pm 0.02$ & $0.54 \pm 0.01$          & $0.62 \pm 0.01$          & $0.59 \pm 0.01$          \\
			\midrule
			11                   & $0.16 \pm 0.08$   & $0.33 \pm 0.10$          & $\mathbf{0.61 \pm 0.08}$ & $0.25 \pm 0.08$ & $0.16 \pm 0.07$          & $0.14 \pm 0.08$          & $0.05 \pm 0.01$          \\
			12                   & $0.42 \pm 0.24$   & $0.33 \pm 0.12$          & $0.15 \pm 0.02$          & $0.51 \pm 0.27$ & $0.31 \pm 0.16$          & $0.53 \pm 0.17$          & $0.48 \pm 0.21$          \\
			13                   & $0.92 \pm 0.17$   & $\mathbf{1.00 \pm 0.00}$ & $0.97 \pm 0.07$          & $0.77 \pm 0.20$ & $\mathbf{1.00 \pm 0.00}$ & $\mathbf{1.00 \pm 0.00}$ & $\mathbf{1.00 \pm 0.00}$ \\
			14                   & $0.57 \pm 0.23$   & $0.54 \pm 0.22$          & $0.55 \pm 0.24$          & $0.37 \pm 0.19$ & $0.51 \pm 0.19$          & $0.47 \pm 0.22$          & $0.59 \pm 0.23$          \\
			15                   & $0.45 \pm 0.07$   & $0.43 \pm 0.03$          & $0.31 \pm 0.02$          & $0.44 \pm 0.09$ & $\mathbf{0.50 \pm 0.05}$ & $0.38 \pm 0.04$          & $0.40 \pm 0.03$          \\
			16                   & $0.57 \pm 0.10$   & $0.60 \pm 0.03$          & $0.36 \pm 0.03$          & $0.58 \pm 0.14$ & $\mathbf{0.61 \pm 0.02}$ & $0.49 \pm 0.03$          & $\mathbf{0.61 \pm 0.02}$ \\
			17                   & $0.36 \pm 0.05$   & $0.43 \pm 0.04$          & $\mathbf{0.54 \pm 0.02}$ & $0.33 \pm 0.04$ & $0.34 \pm 0.01$          & $0.44 \pm 0.06$          & $0.33 \pm 0.02$          \\
			18                   & $0.50 \pm 0.10$   & $0.69 \pm 0.15$          & $0.70 \pm 0.16$          & $0.67 \pm 0.16$ & $0.49 \pm 0.15$          & $0.77 \pm 0.05$          & $\mathbf{0.84 \pm 0.01}$ \\
			19                   & $0.68 \pm 0.10$   & $0.81 \pm 0.06$          & $0.95 \pm 0.01$          & $0.77 \pm 0.06$ & $0.66 \pm 0.09$          & $0.43 \pm 0.09$          & $0.70 \pm 0.08$          \\
			20                   & $0.29 \pm 0.05$   & $0.31 \pm 0.08$          & $0.32 \pm 0.08$          & $0.33 \pm 0.10$ & $0.27 \pm 0.07$          & $0.33 \pm 0.07$          & $0.31 \pm 0.08$          \\
			21                   & $0.54 \pm 0.07$   & $0.65 \pm 0.02$          & $0.56 \pm 0.01$          & $0.62 \pm 0.03$ & $0.52 \pm 0.02$          & $0.68 \pm 0.02$          & $0.56 \pm 0.02$          \\
			22                   & $0.82 \pm 0.12$   & $0.97 \pm 0.02$          & $0.35 \pm 0.15$          & $0.92 \pm 0.10$ & $0.77 \pm 0.09$          & $0.87 \pm 0.07$          & $0.88 \pm 0.07$          \\
			23                   & $0.37 \pm 0.35$   & $\mathbf{1.00 \pm 0.00}$ & $0.24 \pm 0.07$          & $0.71 \pm 0.19$ & $0.45 \pm 0.12$          & $\mathbf{1.00 \pm 0.00}$ & $0.35 \pm 0.09$          \\
			\midrule
			Syn-Cluster ($n=21$) & $0.92 \pm 0.11$   & $0.93 \pm 0.09$          & $0.46 \pm 0.17$          & $0.84 \pm 0.16$ & $0.86 \pm 0.16$          & $\mathbf{0.96 \pm 0.06}$ & $0.95 \pm 0.09$          \\
			Syn-Local ($n=20$)   & $0.55 \pm 0.21$   & $0.66 \pm 0.25$          & $0.73 \pm 0.24$          & $0.58 \pm 0.21$ & $0.66 \pm 0.22$          & $0.58 \pm 0.24$          & $0.60 \pm 0.23$          \\
			Syn-Global ($n=12$)  & $0.78 \pm 0.17$   & $0.87 \pm 0.23$          & $\mathbf{0.96 \pm 0.06}$ & $0.85 \pm 0.18$ & $0.85 \pm 0.20$          & $0.78 \pm 0.28$          & $0.84 \pm 0.21$          \\
			Syn-Dep.\ ($n=4$)    & $0.28 \pm 0.04$   & $0.31 \pm 0.05$          & $0.30 \pm 0.06$          & $0.31 \pm 0.06$ & $0.31 \pm 0.02$          & $0.29 \pm 0.06$          & $0.29 \pm 0.02$          \\
			\bottomrule
		\end{tabular}
	}

\end{table}

\clearpage

\section{Dataset Diversity and Characteristics}
\label{app:dataset_diversity}

Table~\ref{tab:dataset_characteristics_extended} presents an extended overview of the structural properties of the 23 real-world benchmark datasets from ADBench~\cite{han2022adbench} from which our 80 datasets (23 real and 57 synthetic) are constructed. Following our dataset selection protocol ($3 \le d \le 166$), these datasets cover a wide variety of data distributions and real-world applications.

First, the benchmark spans nine distinct application domains, including healthcare, cybersecurity, document analysis, physics, linguistics, chemistry, industrial fault monitoring, radar, and earth observation. The sample size varies considerably, ranging from 80 instances in \textit{14} to 95,156 instances in \textit{01}. Similarly, the anomaly ratio covers both very rare anomalies (0.03\% in \textit{01} and 1.22\% in \textit{22}) and more frequent ones (almost 36\% in \textit{19}).

Second, the datasets exhibit very different feature relationships and geometries. The average feature correlation ranges from 0.17 in \textit{05}, \textit{13}, and \textit{14}, where features are largely independent, to 0.60 in \textit{08} and 0.64 in \textit{22}, where features are strongly correlated, reaching maximum pairwise correlations of 0.96 to 1.00 in \textit{09}, \textit{10}, \textit{17}, \textit{18}, \textit{20}, \textit{21}, and \textit{23}. In addition, the distribution shapes differ substantially: datasets like \textit{11}, \textit{21}, and \textit{22} have smooth, symmetric distributions with low kurtosis, while datasets like \textit{09} and \textit{17} exhibit extreme heavy tails. Finally, the variance explained by the top two principal components ranges from 43.4\% in \textit{17} to 100\% in \textit{12}, showing that our evaluation includes both diffuse and concentrated data spaces. Because the 57 selected synthetic datasets fit Gaussian Mixture Models directly to the normal instances of these 23 base datasets before injecting cluster, local, global, or dependency anomalies, they preserve the dimensionalities and normal manifold geometries of the real benchmarks while systematically varying the anomaly generation mechanism.

These varied characteristics confirm that the selected datasets represent genuinely different data geometries and practical challenges, ensuring that our findings on ensemble diversity are not tied to a single data structure.

\begin{table}[H]
	\centering
	\caption{Extended structural, distributional, and collinearity characteristics of the 23 base ADBench benchmark datasets.}
	\label{tab:dataset_characteristics_extended}

	\resizebox{\textwidth}{!}{
		\begin{tabular}{lrrrrrrrrl}
			\toprule
			\textbf{Code} & \textbf{Samples} & \textbf{Features} & \textbf{Anomaly (\%)} & \textbf{Mean Corr} & \textbf{Max Corr} & \textbf{Skewness} & \textbf{Kurtosis} & \textbf{Top-2 PC (\%)} & \textbf{Category} \\
			\midrule
			01            & 95{,}156         & 3                 & 0.03                  & 0.27               & 0.51              & 1.19              & 43.9              & 98.9                   & Cybersecurity     \\
			02            & 11{,}183         & 6                 & 2.32                  & 0.24               & 0.87              & 4.44              & 62.7              & 61.3                   & Healthcare        \\
			03            & 7{,}200          & 6                 & 7.42                  & 0.25               & 0.79              & 3.89              & 57.6              & 97.1                   & Healthcare        \\
			04            & 3{,}772          & 6                 & 2.47                  & 0.26               & 0.77              & 3.59              & 51.8              & 83.0                   & Healthcare        \\
			05            & 768              & 8                 & 34.90                 & 0.17               & 0.54              & 1.10              & 2.7               & 95.0                   & Healthcare        \\
			06            & 340              & 9                 & 9.12                  & 0.30               & 0.75              & 2.87              & 23.3              & 62.1                   & Document          \\
			07            & 223              & 9                 & 4.48                  & 0.42               & 0.85              & 2.77              & 10.0              & 66.3                   & Healthcare        \\
			08            & 683              & 9                 & 34.99                 & 0.60               & 0.91              & 1.46              & 1.6               & 76.2                   & Healthcare        \\
			09            & 5{,}393          & 10                & 9.46                  & 0.29               & 0.96              & 14.78             & 643.5             & 99.6                   & Document          \\
			10            & 19{,}020         & 10                & 35.16                 & 0.28               & 0.98              & 1.08              & 4.3               & 58.0                   & Physics           \\
			\midrule
			11            & 1{,}456          & 12                & 3.43                  & 0.27               & 0.81              & 0.25              & -0.3              & 54.1                   & Linguistics       \\
			12            & 129              & 13                & 7.75                  & 0.26               & 0.81              & 0.61              & 0.4               & 100.0                  & Chemistry         \\
			13            & 148              & 18                & 4.05                  & 0.17               & 0.62              & 2.25              & 8.0               & 62.7                   & Healthcare        \\
			14            & 80               & 19                & 16.25                 & 0.17               & 0.65              & 1.18              & 0.7               & 92.6                   & Healthcare        \\
			15            & 2{,}114          & 21                & 22.04                 & 0.23               & 0.95              & 2.47              & 23.2              & 67.6                   & Healthcare        \\
			16            & 1{,}831          & 21                & 9.61                  & 0.22               & 0.94              & 2.27              & 19.9              & 44.6                   & Healthcare        \\
			17            & 1{,}941          & 27                & 34.67                 & 0.25               & 1.00              & 3.90              & 109.3             & 43.4                   & Industrial        \\
			18            & 367              & 30                & 2.72                  & 0.32               & 1.00              & 1.78              & 8.1               & 99.8                   & Healthcare        \\
			19            & 351              & 32                & 35.90                 & 0.24               & 0.83              & 0.55              & 0.2               & 44.1                   & Radar             \\
			20            & 198              & 33                & 23.74                 & 0.29               & 1.00              & 1.12              & 2.6               & 54.5                   & Healthcare        \\
			21            & 6{,}435          & 36                & 31.64                 & 0.50               & 0.96              & 0.43              & -0.2              & 86.4                   & Earth Obs.        \\
			22            & 5{,}803          & 36                & 1.22                  & 0.64               & 0.95              & 0.21              & -0.4              & 84.8                   & Earth Obs.        \\
			23            & 3{,}062          & 166               & 3.17                  & 0.29               & 0.99              & 0.75              & 3.5               & 57.1                   & Chemistry         \\
			\bottomrule
		\end{tabular}
	}

\end{table}

\clearpage

\section{Detailed Statistical Validation of the Mantel Test}
\label{sec:mantel_details}

To evaluate the significance of the Mantel test presented in Figure~\ref{fig:corr}, we computed 95\% confidence intervals, exact permutation $p$-values ($100{,}000$ permutations), and corrected values using both Holm--Bonferroni ($p_{\mathrm{Holm}}$) and Benjamini--Hochberg ($q_{\mathrm{FDR}}$) procedures. Specifically, the 95\% confidence intervals were computed empirically via non-parametric paired bootstrap with 2,000 resamples with replacement across the pairwise model distance comparisons (resampling the $\binom{14}{2} = 91$ upper-triangular model pairs from the mean $14 \times 14$ distance matrices). Because resampling pairs directly ignores the dependence between pairs that share a model, these intervals are only descriptive and can be narrower than the true uncertainty (for example, some non-significant pairs still have positive intervals). All significance tests therefore rely only on the Mantel permutation $p$-values (and their Holm and FDR adjustments), where rows and columns are permuted together to account for pairwise dependence. Table~\ref{tab:mantel_stats_full} presents all pairwise results.

Our results across the 80 datasets show that 20 out of the 28 matrix pairs exhibit statistically significant positive correlations after Benjamini--Hochberg FDR correction ($q_{\mathrm{FDR}} < 0.05$), all 20 achieving a large effect size ($r \ge 0.54$), with 17 pairs also passing the conservative Holm--Bonferroni correction ($p_{\mathrm{Holm}} < 0.05$). In particular, standardizing the functional curves in $S^{\mathrm{PD}}_{\mathrm{MAE}}$ and $S^{\mathrm{ALE}}_{\mathrm{MAE}}$ yields strong alignment between Pearson and MAE operators within the same global method ($r = 0.90$, $\text{CI} = [+0.88, +0.92]$ for PD; $r = 0.85$, $\text{CI} = [+0.78, +0.89]$ for ALE; and $r = 0.78$, $\text{CI} = [+0.69, +0.85]$ between $S^{\mathrm{PD}}_{\mathrm{MAE}}$ and $S^{\mathrm{ALE}}_{\mathrm{MAE}}$). Furthermore, both ALE metrics ($S^{\mathrm{ALE}}_{\mathrm{Pearson}}$ and $S^{\mathrm{ALE}}_{\mathrm{MAE}}$) correlate significantly with all four local SHAP and LIME matrices ($r \in [0.54, 0.87]$, all $q_{\mathrm{FDR}} \le 0.0193$ and 95\% CIs strictly positive), confirming a robust structural consensus across local attributions and conditional global effects. Conversely, the 8 non-significant pairs ($q_{\mathrm{FDR}} \ge 0.05$) predominantly involve comparisons between PD ($S^{\mathrm{PD}}_{\mathrm{Pearson}}$ or $S^{\mathrm{PD}}_{\mathrm{MAE}}$) and LIME ($r \in [0.04, 0.23]$, $q_{\mathrm{FDR}} \ge 0.3969$) or $S^{\mathrm{SHAP}}_{\mathrm{NDCG}}$ ($r \in [0.42, 0.44]$, $q_{\mathrm{FDR}} \ge 0.0775$). This confirms that PD's marginal independence assumption introduces structural distortions under feature collinearity that decouple its similarity rankings from local surrogate explanations.

\clearpage

\begin{table*}[t]
	\centering
	\footnotesize
	\renewcommand{\arraystretch}{1.2}
	\caption{Pairwise Mantel test statistics across all 28 diversity matrix pairs ($100{,}000$ permutations) on the 80 selected ADBench datasets (23 real and 57 synthetic). CIs are 95\% empirical bootstrap confidence intervals (2,000 resamples of the 91 model pairs, shown descriptively; significance is based only on the row/column Mantel permutation $p$-values). $p_{\mathrm{Holm}}$ and $q_{\mathrm{FDR}}$ denote Holm--Bonferroni and Benjamini--Hochberg adjusted values, respectively. Effect sizes follow Cohen guidelines ($|r| \ge 0.50$: Large, $0.30 \le |r| < 0.50$: Medium, $0.10 \le |r| < 0.30$: Small, $|r| < 0.10$: Negligible).}
	\label{tab:mantel_stats_full}

	\resizebox{\textwidth}{!}{%
		\begin{tabular}{ll ccc cc l}
			\toprule
			\textbf{Metric 1}                      & \textbf{Metric 2}                      & \textbf{Mantel $r$} & \textbf{95\% CI} & \textbf{Raw $p$} & \textbf{$p_{\mathrm{Holm}}$} & \textbf{$q_{\mathrm{FDR}}$} & \textbf{Effect Size} \\
			\midrule
			\multicolumn{8}{l}{\textit{\textbf{Statistically Significant Pairs ($q_{\mathrm{FDR}} < 0.05$)}}}                                                                                                                               \\
			$S^{\mathrm{LIME}}_{\mathrm{Pearson}}$ & $S^{\mathrm{LIME}}_{\mathrm{NDCG}}$    & +0.94               & [+0.91, +0.96]   & $< 10^{-4}$      & 0.0003                       & $< 10^{-4}$                 & Large                \\
			$S^{\mathrm{PD}}_{\mathrm{Pearson}}$   & $S^{\mathrm{PD}}_{\mathrm{MAE}}$       & +0.90               & [+0.88, +0.92]   & $< 10^{-4}$      & 0.0003                       & $< 10^{-4}$                 & Large                \\
			$S^{\mathrm{LIME}}_{\mathrm{Pearson}}$ & $S^{\mathrm{ALE}}_{\mathrm{Pearson}}$  & +0.87               & [+0.82, +0.91]   & $< 10^{-4}$      & 0.0003                       & $< 10^{-4}$                 & Large                \\
			$S^{\mathrm{SHAP}}_{\mathrm{Pearson}}$ & $S^{\mathrm{SHAP}}_{\mathrm{NDCG}}$    & +0.87               & [+0.82, +0.92]   & $< 10^{-4}$      & 0.0003                       & $< 10^{-4}$                 & Large                \\
			$S^{\mathrm{ALE}}_{\mathrm{Pearson}}$  & $S^{\mathrm{ALE}}_{\mathrm{MAE}}$      & +0.85               & [+0.78, +0.89]   & $< 10^{-4}$      & 0.0003                       & $< 10^{-4}$                 & Large                \\
			$S^{\mathrm{LIME}}_{\mathrm{NDCG}}$    & $S^{\mathrm{ALE}}_{\mathrm{Pearson}}$  & +0.80               & [+0.72, +0.87]   & $< 10^{-4}$      & 0.0009                       & 0.0002                      & Large                \\
			$S^{\mathrm{PD}}_{\mathrm{MAE}}$       & $S^{\mathrm{ALE}}_{\mathrm{MAE}}$      & +0.78               & [+0.69, +0.85]   & $< 10^{-4}$      & 0.0005                       & $< 10^{-4}$                 & Large                \\
			$S^{\mathrm{SHAP}}_{\mathrm{Pearson}}$ & $S^{\mathrm{PD}}_{\mathrm{Pearson}}$   & +0.74               & [+0.66, +0.81]   & 0.0002           & 0.0036                       & 0.0006                      & Large                \\
			$S^{\mathrm{SHAP}}_{\mathrm{Pearson}}$ & $S^{\mathrm{ALE}}_{\mathrm{MAE}}$      & +0.73               & [+0.63, +0.81]   & 0.0002           & 0.0036                       & 0.0006                      & Large                \\
			$S^{\mathrm{SHAP}}_{\mathrm{NDCG}}$    & $S^{\mathrm{LIME}}_{\mathrm{NDCG}}$    & +0.73               & [+0.61, +0.82]   & 0.0009           & 0.0158                       & 0.0022                      & Large                \\
			$S^{\mathrm{SHAP}}_{\mathrm{Pearson}}$ & $S^{\mathrm{PD}}_{\mathrm{MAE}}$       & +0.72               & [+0.60, +0.80]   & 0.0009           & 0.0160                       & 0.0022                      & Large                \\
			$S^{\mathrm{SHAP}}_{\mathrm{NDCG}}$    & $S^{\mathrm{ALE}}_{\mathrm{Pearson}}$  & +0.69               & [+0.57, +0.79]   & 0.0005           & 0.0097                       & 0.0014                      & Large                \\
			$S^{\mathrm{SHAP}}_{\mathrm{NDCG}}$    & $S^{\mathrm{LIME}}_{\mathrm{Pearson}}$ & +0.67               & [+0.54, +0.77]   & 0.0019           & 0.0248                       & 0.0033                      & Large                \\
			$S^{\mathrm{LIME}}_{\mathrm{Pearson}}$ & $S^{\mathrm{ALE}}_{\mathrm{MAE}}$      & +0.66               & [+0.54, +0.76]   & 0.0014           & 0.0199                       & 0.0027                      & Large                \\
			$S^{\mathrm{SHAP}}_{\mathrm{Pearson}}$ & $S^{\mathrm{ALE}}_{\mathrm{Pearson}}$  & +0.66               & [+0.52, +0.78]   & 0.0012           & 0.0187                       & 0.0024                      & Large                \\
			$S^{\mathrm{SHAP}}_{\mathrm{Pearson}}$ & $S^{\mathrm{LIME}}_{\mathrm{Pearson}}$ & +0.63               & [+0.47, +0.76]   & 0.0061           & 0.0669                       & 0.0095                      & Large                \\
			$S^{\mathrm{SHAP}}_{\mathrm{NDCG}}$    & $S^{\mathrm{ALE}}_{\mathrm{MAE}}$      & +0.58               & [+0.43, +0.70]   & 0.0034           & 0.0406                       & 0.0056                      & Large                \\
			$S^{\mathrm{PD}}_{\mathrm{Pearson}}$   & $S^{\mathrm{ALE}}_{\mathrm{MAE}}$      & +0.58               & [+0.45, +0.70]   & 0.0012           & 0.0187                       & 0.0024                      & Large                \\
			$S^{\mathrm{SHAP}}_{\mathrm{Pearson}}$ & $S^{\mathrm{LIME}}_{\mathrm{NDCG}}$    & +0.57               & [+0.40, +0.71]   & 0.0146           & 0.1313                       & 0.0204                      & Large                \\
			$S^{\mathrm{LIME}}_{\mathrm{NDCG}}$    & $S^{\mathrm{ALE}}_{\mathrm{MAE}}$      & +0.54               & [+0.39, +0.67]   & 0.0131           & 0.1312                       & 0.0193                      & Large                \\
			\midrule
			\multicolumn{8}{l}{\textit{\textbf{Non-Significant Pairs ($q_{\mathrm{FDR}} \ge 0.05$)}}}                                                                                                                                       \\
			$S^{\mathrm{SHAP}}_{\mathrm{NDCG}}$    & $S^{\mathrm{PD}}_{\mathrm{Pearson}}$   & +0.44               & [+0.29, +0.59]   & 0.0756           & 0.4752                       & 0.0920                      & Medium               \\
			$S^{\mathrm{SHAP}}_{\mathrm{NDCG}}$    & $S^{\mathrm{PD}}_{\mathrm{MAE}}$       & +0.42               & [+0.24, +0.61]   & 0.0609           & 0.4752                       & 0.0775                      & Medium               \\
			$S^{\mathrm{PD}}_{\mathrm{MAE}}$       & $S^{\mathrm{ALE}}_{\mathrm{Pearson}}$  & +0.42               & [+0.24, +0.58]   & 0.0594           & 0.4752                       & 0.0775                      & Medium               \\
			$S^{\mathrm{PD}}_{\mathrm{Pearson}}$   & $S^{\mathrm{ALE}}_{\mathrm{Pearson}}$  & +0.29               & [+0.09, +0.49]   & 0.2318           & 1.0000                       & 0.2705                      & Small                \\
			$S^{\mathrm{LIME}}_{\mathrm{Pearson}}$ & $S^{\mathrm{PD}}_{\mathrm{MAE}}$       & +0.23               & [+0.03, +0.42]   & 0.3544           & 1.0000                       & 0.3969                      & Small                \\
			$S^{\mathrm{LIME}}_{\mathrm{Pearson}}$ & $S^{\mathrm{PD}}_{\mathrm{Pearson}}$   & +0.12               & [-0.09, +0.32]   & 0.7252           & 1.0000                       & 0.7521                      & Small                \\
			$S^{\mathrm{LIME}}_{\mathrm{NDCG}}$    & $S^{\mathrm{PD}}_{\mathrm{MAE}}$       & +0.12               & [-0.09, +0.32]   & 0.6452           & 1.0000                       & 0.6948                      & Small                \\
			$S^{\mathrm{LIME}}_{\mathrm{NDCG}}$    & $S^{\mathrm{PD}}_{\mathrm{Pearson}}$   & +0.04               & [-0.16, +0.25]   & 0.9142           & 1.0000                       & 0.9142                      & Negligible           \\
			\bottomrule
		\end{tabular}
	}

\end{table*}

\clearpage

\section{Robustness to Score-Normalized Ensemble Aggregation}
\label{sec:app_aggregation}

Our main benchmark combines the three detectors in each ensemble using rank averaging (Section~\ref{sec:divandperf}) so that different score scales across detectors do not bias the results. To verify that our conclusions do not depend on using ranks, we repeated the full correlation analysis across all 80 datasets using two normalized score-averaging rules: min--max normalization to $[0,1]$ (\textit{MinMax-Mean}) and $z$-score standardization (\textit{Z-Mean}). For both rules, each detector's anomaly scores are normalized on each test split before averaging across the triplet. Table~\ref{tab:agg_robustness} summarizes the results.

All of our main explainability findings remain intact under both normalization schemes. Without controlling for model quality, raw correlations stay negative on average and output diversity still falls into the minority-error trap ($r = +0.852$ under \textit{MinMax-Mean} and $r = +0.862$ under \textit{Z-Mean}, versus $r = +0.034$ and $r = +0.076$ for $D_{\mathrm{MAE}}^{\mathrm{ALE}}$). Once mean individual performance $\bar{\mathcal{P}}_{\mathrm{indiv}}$ is controlled for, every diversity metric again becomes significantly positive ($p \le 0.0041$ for \textit{MinMax-Mean} and $p \le 0.0016$ for \textit{Z-Mean}). The ranking of XAI methods also stays the same: global ALE remains the strongest and most consistent XAI paradigm ($p \le 4.23 \times 10^{-4}$ over PD for both Pearson and MAE), and SHAP remains more consistent than LIME across the benchmark.

The main difference compared to rank averaging is that normalized score averaging gives higher partial correlations to the two output baselines, while still leaving $D_{\mathrm{Pearson}}^{\mathrm{Scores}}$ noticeably more variable across datasets than $D_{\mathrm{MAE}}^{\mathrm{ALE}}$. Because normalized averaging preserves the shape and sharp peaks of continuous anomaly scores, confident detections stand out more clearly once model quality is held constant. In contrast, averaging unnormalized raw scores (\textit{Raw-Mean}) fails because detectors with larger numeric scales dominate the ensemble, erasing statistical significance for ALE ($p = 0.1239$ for $D_{\mathrm{MAE}}^{\mathrm{ALE}}$ and $p = 0.4675$ for $D_{\mathrm{Pearson}}^{\mathrm{ALE}}$). Rank averaging therefore provides a clean, scale-free baseline for the main study, while \textit{MinMax-Mean} and \textit{Z-Mean} confirm that our XAI conclusions hold regardless of how normalized scores are combined.

\begin{table}[H]
	\centering
	\caption{Correlation results ($\times 10^2$) across all 80 datasets under normalized score averaging: \textit{MinMax-Mean} (left) and \textit{Z-Mean} (right). Each side reports the unsupervised raw median and the partial correlation $r\big(D, \mathrm{AUCPR} \mid \bar{\mathcal{P}}_{\mathrm{indiv}}\big)$ (mean $\pm$ std, median, positive count $>0$, and one-sided Wilcoxon $p$-value). Bold indicates $p < 0.05$ and the highest value per column.}
	\label{tab:agg_robustness}

	\renewcommand{\arraystretch}{1.12}
	\resizebox{\textwidth}{!}{%
		\begin{tabular}{l ccccc ccccc}
			\toprule
			                                         & \multicolumn{5}{c}{\textbf{\textit{MinMax-Mean} Aggregation ($n = 80$)}} & \multicolumn{5}{c}{\textbf{\textit{Z-Mean} Aggregation ($n = 80$)}}                                                                                                                                                                                                                                \\
			\cmidrule(lr){2-6} \cmidrule(lr){7-11}
			                                         & \textbf{Raw}                                                             & \multicolumn{4}{c}{\textbf{Partial Correlation ($\times 10^2$)}}    & \textbf{Raw}      & \multicolumn{4}{c}{\textbf{Partial Correlation ($\times 10^2$)}}                                                                                                                                         \\
			\cmidrule(lr){2-2} \cmidrule(lr){3-6} \cmidrule(lr){7-7} \cmidrule(lr){8-11}
			\textbf{Diversity Metric}                & \textbf{Med.}                                                            & \textbf{Mean $\pm$ Std}                                             & \textbf{Med.}     & \textbf{Pos.}                                                    & \textbf{Wilcoxon $p$} & \textbf{Med.}    & \textbf{Mean $\pm$ Std}     & \textbf{Med.}     & \textbf{Pos.}    & \textbf{Wilcoxon $p$} \\
			\midrule
			\multicolumn{11}{l}{\textit{Local Explainability}}                                                                                                                                                                                                                                                                                                                                                                       \\
			$D_{\mathrm{Pearson}}^{\mathrm{SHAP}}$   & $-5.00$                                                                  & $+12.75 \pm 22.64$                                                  & $+14.14$          & $58/80$                                                          & $\mathbf{< 10^{-4}}$  & $-6.37$          & $+15.38 \pm 22.88$          & $+18.28$          & $64/80$          & $\mathbf{< 10^{-4}}$  \\
			$D_{\mathrm{NDCG}}^{\mathrm{SHAP}}$      & $-11.96$                                                                 & $+10.19 \pm 27.15$                                                  & $+12.52$          & $56/80$                                                          & $\mathbf{0.0003}$     & $-11.60$         & $+13.97 \pm 27.42$          & $+13.70$          & $59/80$          & $\mathbf{< 10^{-4}}$  \\
			$D_{\mathrm{Pearson}}^{\mathrm{LIME}}$   & $-14.20$                                                                 & $+12.46 \pm 27.22$                                                  & $+9.50$           & $51/80$                                                          & $\mathbf{0.0001}$     & $-13.13$         & $+12.65 \pm 28.64$          & $+12.72$          & $53/80$          & $\mathbf{0.0001}$     \\
			$D_{\mathrm{NDCG}}^{\mathrm{LIME}}$      & $-14.17$                                                                 & $+10.85 \pm 26.51$                                                  & $+13.73$          & $52/80$                                                          & $\mathbf{0.0002}$     & $-16.18$         & $+12.75 \pm 26.72$          & $+16.60$          & $55/80$          & $\mathbf{< 10^{-4}}$  \\
			\midrule
			\multicolumn{11}{l}{\textit{Global Explainability}}                                                                                                                                                                                                                                                                                                                                                                      \\
			$D_{\mathrm{Pearson}}^{\mathrm{PD}}$     & $-0.13$                                                                  & $+6.03 \pm 19.77$                                                   & $+6.37$           & $51/80$                                                          & $\mathbf{0.0041}$     & $-4.23$          & $+5.18 \pm 18.71$           & $+6.98$           & $54/80$          & $\mathbf{0.0016}$     \\
			$D_{\mathrm{MAE}}^{\mathrm{PD}}$         & $\mathbf{+2.01}$                                                         & $+10.46 \pm 22.55$                                                  & $+11.20$          & $58/80$                                                          & $\mathbf{< 10^{-4}}$  & $\mathbf{-0.90}$ & $+8.58 \pm 20.51$           & $+10.80$          & $54/80$          & $\mathbf{0.0002}$     \\
			$D_{\mathrm{Pearson}}^{\mathrm{ALE}}$    & $-7.38$                                                                  & $+20.41 \pm 27.46$                                                  & $+25.82$          & $61/80$                                                          & $\mathbf{< 10^{-4}}$  & $-9.03$          & $+19.95 \pm 28.69$          & $+25.39$          & $63/80$          & $\mathbf{< 10^{-4}}$  \\
			$D_{\mathrm{MAE}}^{\mathrm{ALE}}$        & $-1.22$                                                                  & $+18.79 \pm 24.12$                                                  & $+21.79$          & $65/80$                                                          & $\mathbf{< 10^{-4}}$  & $-7.55$          & $+18.17 \pm 24.31$          & $+18.96$          & $62/80$          & $\mathbf{< 10^{-4}}$  \\
			\midrule
			\multicolumn{11}{l}{\textit{Baselines}}                                                                                                                                                                                                                                                                                                                                                                                  \\
			$D_{\mathrm{Pearson}}^{\mathrm{Scores}}$ & $-14.14$                                                                 & $\mathbf{+41.21 \pm 33.79}$                                         & $\mathbf{+47.24}$ & $68/80$                                                          & $\mathbf{< 10^{-4}}$  & $-19.23$         & $\mathbf{+39.79 \pm 33.91}$ & $\mathbf{+45.45}$ & $68/80$          & $\mathbf{< 10^{-4}}$  \\
			$D_{\mathrm{Jaccard}}^{\mathrm{Pred}}$   & $-11.42$                                                                 & $+38.25 \pm 28.20$                                                  & $+42.64$          & $\mathbf{72/80}$                                                 & $\mathbf{< 10^{-4}}$  & $-12.31$         & $+37.14 \pm 29.19$          & $+40.12$          & $\mathbf{71/80}$ & $\mathbf{< 10^{-4}}$  \\
			\bottomrule
		\end{tabular}%
	}

\end{table}

\clearpage

\section{Sensitivity Analysis on Independent Parent Datasets}
\label{sec:app_real_blocks}

In our primary Wilcoxon and Friedman tests (Tables~\ref{tab:partial_correlations} and~\ref{tab:partial_correlations_dim}, Figure~\ref{fig:cd_diagram_partial}), the 23 real datasets and their 57 synthetic variants are treated as $n = 80$ separate observations. Because each synthetic variant is generated from a Gaussian Mixture Model fitted to one of the 23 real datasets (forming 23 groups of 2 to 5 datasets), variants sharing the same parent dataset are not independent. To check the impact of this grouping, Table~\ref{tab:partial_correlations_23} repeats the partial-correlation tests with $n = 23$ independent units in two ways: using the 23 real datasets alone, and averaging each real dataset with its synthetic variants into 23 parent-dataset blocks.

With the $n = 23$ parent blocks, all ten diversity metrics remain significantly positive under the one-sided Wilcoxon test ($p \le 0.0117$). In this grouped view, $D_{\mathrm{MAE}}^{\mathrm{ALE}}$ is positive on $22/23$ blocks and both ALE metrics have lower cross-block standard deviations than the output baselines. The Friedman test also remains significant ($\chi^2 = 32.45, p = 1.67 \times 10^{-4}$): $D_{\mathrm{Pearson}}^{\mathrm{ALE}}$ (average rank $4.13$) shows no significant difference with $D_{\mathrm{Jaccard}}^{\mathrm{Pred}}$ (rank $3.96$, $p = 0.2861$) or $D_{\mathrm{Pearson}}^{\mathrm{Scores}}$ (rank $4.30$, $p = 0.4274$), while both ALE metrics yield higher correlations than PD ($p = 0.0015$ for Pearson; $p = 0.0027$ for MAE).

On the $n = 23$ real datasets alone, $8/10$ metrics remain significant ($p \le 0.0374$), including both ALE metrics ($p = 0.0008$ and $p = 0.0009$). With this smaller sample size, $D_{\mathrm{Pearson}}^{\mathrm{LIME}}$ ($p = 0.0557$) and $D_{\mathrm{Pearson}}^{\mathrm{SHAP}}$ ($p = 0.0801$) are slightly above the $0.05$ threshold, and the Friedman test is no longer significant ($\chi^2 = 12.55, p = 0.1839$). Overall, the main positive trends remain consistent when accounting for the 23 parent datasets.

\begin{table}[H]
	\centering
	\caption{Partial-correlation sensitivity check ($\times 10^2$) at the parent-dataset level ($n = 23$): real datasets alone (left) and independent parent-dataset blocks averaging each real dataset with its synthetic variants (right). Each side reports mean $\pm$ std, median, positive count ($>0$), and one-sided Wilcoxon $p$-value ($H_1$: median $>0$). Bold indicates $p < 0.05$ and the highest value per column.}
	\label{tab:partial_correlations_23}

	\renewcommand{\arraystretch}{1.12}
	\resizebox{\textwidth}{!}{%
		\begin{tabular}{l cccc cccc}
			\toprule
			                                         & \multicolumn{4}{c}{\textbf{Real Datasets Alone ($n = 23$)}} & \multicolumn{4}{c}{\textbf{Independent Parent Blocks ($n = 23$)}}                                                                                                                                         \\
			\cmidrule(lr){2-5} \cmidrule(lr){6-9}
			\textbf{Diversity Metric}                & \textbf{Mean $\pm$ Std}                                     & \textbf{Median}                                                   & \textbf{Pos.}    & \textbf{Wilcoxon $p$} & \textbf{Mean $\pm$ Std}     & \textbf{Median}   & \textbf{Pos.}    & \textbf{Wilcoxon $p$} \\
			\midrule
			\multicolumn{9}{l}{\textit{Local Explainability}}                                                                                                                                                                                                                                                                  \\
			$D_{\mathrm{Pearson}}^{\mathrm{SHAP}}$   & $+6.89 \pm 31.01$                                           & $+15.13$                                                          & $16/23$          & $0.0801$              & $+14.36 \pm 16.67$          & $+15.65$          & $19/23$          & $\mathbf{0.0002}$     \\
			$D_{\mathrm{NDCG}}^{\mathrm{SHAP}}$      & $+11.19 \pm 28.52$                                          & $+13.57$                                                          & $18/23$          & $\mathbf{0.0208}$     & $+15.30 \pm 14.50$          & $+14.31$          & $20/23$          & $\mathbf{< 10^{-4}}$  \\
			$D_{\mathrm{Pearson}}^{\mathrm{LIME}}$   & $+10.53 \pm 33.16$                                          & $+12.35$                                                          & $14/23$          & $0.0557$              & $+15.59 \pm 18.48$          & $+15.15$          & $19/23$          & $\mathbf{0.0001}$     \\
			$D_{\mathrm{NDCG}}^{\mathrm{LIME}}$      & $+8.91 \pm 26.60$                                           & $+8.19$                                                           & $16/23$          & $\mathbf{0.0374}$     & $+15.83 \pm 13.73$          & $+15.30$          & $20/23$          & $\mathbf{< 10^{-4}}$  \\
			\midrule
			\multicolumn{9}{l}{\textit{Global Explainability}}                                                                                                                                                                                                                                                                 \\
			$D_{\mathrm{Pearson}}^{\mathrm{PD}}$     & $+9.75 \pm 23.60$                                           & $+15.41$                                                          & $14/23$          & $\mathbf{0.0303}$     & $+7.01 \pm 14.49$           & $+5.07$           & $17/23$          & $\mathbf{0.0117}$     \\
			$D_{\mathrm{MAE}}^{\mathrm{PD}}$         & $+13.08 \pm 20.95$                                          & $+14.68$                                                          & $17/23$          & $\mathbf{0.0034}$     & $+9.86 \pm 13.38$           & $+9.64$           & $19/23$          & $\mathbf{0.0012}$     \\
			$D_{\mathrm{Pearson}}^{\mathrm{ALE}}$    & $+17.74 \pm 26.05$                                          & $+14.82$                                                          & $18/23$          & $\mathbf{0.0009}$     & $+20.39 \pm 15.35$          & $+19.63$          & $20/23$          & $\mathbf{< 10^{-4}}$  \\
			$D_{\mathrm{MAE}}^{\mathrm{ALE}}$        & $+15.48 \pm 21.65$                                          & $+14.51$                                                          & $\mathbf{19/23}$ & $\mathbf{0.0008}$     & $+17.82 \pm 13.58$          & $+16.50$          & $\mathbf{22/23}$ & $\mathbf{< 10^{-4}}$  \\
			\midrule
			\multicolumn{9}{l}{\textit{Baselines}}                                                                                                                                                                                                                                                                             \\
			$D_{\mathrm{Pearson}}^{\mathrm{Scores}}$ & $\mathbf{+21.22 \pm 40.63}$                                 & $\mathbf{+30.65}$                                                 & $16/23$          & $\mathbf{0.0082}$     & $+24.63 \pm 28.80$          & $+18.50$          & $20/23$          & $\mathbf{< 10^{-4}}$  \\
			$D_{\mathrm{Jaccard}}^{\mathrm{Pred}}$   & $+18.68 \pm 39.81$                                          & $+25.94$                                                          & $16/23$          & $\mathbf{0.0224}$     & $\mathbf{+25.42 \pm 24.30}$ & $\mathbf{+21.66}$ & $20/23$          & $\mathbf{< 10^{-4}}$  \\
			\bottomrule
		\end{tabular}%
	}

\end{table}

\end{document}